\documentclass[11pt,a4paper]{article}

\usepackage[T1]{fontenc}
\usepackage{lmodern}

\usepackage{amsmath,amssymb,amsfonts,amsthm}
\usepackage{algorithm}
\usepackage{algorithmic}
\usepackage{caption}
\usepackage{subcaption}
\usepackage{graphicx}
\usepackage{booktabs}
\usepackage[square,numbers,sort&compress]{natbib}
\usepackage{multirow}
\usepackage{tabularx}
\usepackage[hypertexnames=false]{hyperref}
\usepackage[capitalise,nameinlink]{cleveref}
\usepackage{xcolor}
\usepackage{bm}
\usepackage{mathtools}
\usepackage{autonum}
\usepackage[margin=2.54cm]{geometry}

\newtheorem{proposition}{Proposition}
\newtheorem{lemma}{Lemma}
\newtheorem{corollary}{Corollary}

\newcommand{\R}{\mathbb{R}}
\newcommand{\E}{\mathbb{E}}
\newcommand{\Pcal}{\mathcal{P}}
\newcommand{\dd}{\mathrm{d}}
\newcommand{\MMD}{\mathrm{MMD}}
\newcommand{\KL}{\mathrm{KL}}

\newcolumntype{Y}{>{\raggedright\arraybackslash}X}

\DeclareMathOperator*{\argmin}{arg\,min}

\DeclareMathOperator{\ED}{ED}

\usepackage{authblk}

\title{Nonlinear Data Assimilation with Small Ensembles via a Non-Bayesian Variational Objective}

\author[1]{Haoran Liu}
\author[2]{Yuyang Liu}
\author[3]{Zhuoyuan Li%
\thanks{Corresponding to: \href{mailto:zy.li@nus.edu.sg}{\texttt{zy.li@nus.edu.sg}} (Z.L.), \href{mailto:pzhang@pku.edu.cn}{\texttt{pzhang@pku.edu.cn}} (P.Z.)}%
}
\author[2,1]{Pingwen Zhang%
\protect\footnotemark[1]%
}

\affil[1]{
School of Mathematics and Statistics, Wuhan University, Wuhan 430072, China
}
\affil[2]{
School of Mathematical Sciences, Peking University, Beijing 100871, China
}
\affil[3]{
Institute for Functional Intelligent Materials, National University of Singapore,
Singapore 117544, Singapore
}

\date{\vspace{-5ex}}
\begin{document}
\maketitle

\begin{abstract}
Sequential data assimilation estimates evolving dynamical states by combining model forecasts with partial, noisy observations.
In ensemble-based methods, standard Bayesian filtering can be cast as minimizing the expected observational negative log-likelihood regularized by the Kullback--Leibler (KL) divergence to the forecast prior.
However, in high-dimensional regimes with small ensembles, forecast information is available only through a limited number of samples, which are often insufficient to reliably reconstruct a forecast density or score.
We resolve this issue by replacing the KL divergence with the squared energy distance (ED) measured directly against the empirical forecast measure.
Requiring no prior density or score reconstruction, the resulting non-Bayesian variational objective is well-posed, permits analysis mass beyond the forecast support, and yields an analysis operator that is non-expansive under forecast perturbations.
We propose EDFlow, which realizes this analysis through interacting particles driven directly by the forecast samples.
To assimilate spatially sparse nonlinear observations, we decouple the empirical ED objective from the particle transport geometry via localized covariance preconditioning (EDFlow-M) and coordinatewise kernel aggregation (EDFlow-MK). We also provide an alternative that performs the analysis in a learned latent space (Latent EDFlow).
Numerical experiments show that EDFlow can recover rapidly from abrupt regime switches and unmodeled shocks, consistent with the bounded pull toward the forecast ensemble.
Under high-dimensional sparse observations, our proposed variants exhibit a clear accuracy--efficiency trade-off as well. Overall, this non-Bayesian variational framework offers a viable pathway toward robust nonlinear data assimilation in computationally constrained, small-ensemble regimes.
\end{abstract}
\section{Introduction}
\label{sec:introduction}
Estimating evolving physical states from partial measurements is a central challenge across weather prediction, ocean state estimation~\citep{ghil1991assimilation,carrassi2018data}, reservoir characterization~\citep{aanonsen2009ensemble}, and unsteady fluid-flow reconstruction~\citep{mons2016reconstruction}.
In these applications, numerical models and observations supply complementary information.
Dynamical models describe temporal evolution and spatial coupling, yet their forecasts accumulate uncertainty due to chaotic sensitivity to initial conditions~\citep{lorenz1963deterministic}, model approximations, and unresolved physical processes~\citep{kalnay2003atmospheric}.
Observations directly constrain the state through measurements, but they are typically noisy, incomplete, and related to the underlying variables through indirect, nonlinear maps~\citep{carrassi2018data}.
Data assimilation (DA) reconciles these two sources of information to track evolving physical states over time~\citep{ledimet1986variational,talagrand1997assimilation}.
This work focuses on sequential DA, which proceeds through a recurring forecast--analysis cycle, the dynamical model propagates a state estimate and its uncertainty forward, and incoming observations inform an analysis that initializes the next forecast~\citep{kalman1960filtering,evensen1994enkf,houtekamer1998enkf}.
The central challenge is to extract information from partial, nonlinear measurements while preserving coherent forecast structure and reliable uncertainty estimates through repeated updates.

Bayesian filtering~\citep{doucet2001smc} provides a probabilistic framework for this cycle.
The dynamical model pushes the previous analysis distribution forward to a forecast law, and conditioning on the new observation yields the Bayesian analysis law~\citep{doucet2001smc,reich2015probabilistic}.
Since nonlinear dynamics and observation operators generally produce non-Gaussian filtering distributions~\citep{law2015data}, ensemble methods represent uncertainty through finite collections of state samples, which are propagated through the model and updated using observations~\citep{evensen1994enkf,evensen2022data,reich2015probabilistic}.
However, for computationally expensive models, the ensemble size is typically much smaller than the state dimension $d$~\citep{houtekamer2016review}.
We focus on this small-ensemble regime ($N \ll d$) with spatially sparse, nonlinear observations.
When observations directly constrain only a subset of state variables, estimating the remaining components relies on cross-variable statistical dependence, which is difficult to represent reliably with few ensemble members.
At each analysis step, forecast information is supplied through the finite ensemble, while the observation negative log-likelihood and its state gradient can be evaluated at candidate states.
The task is to construct an analysis ensemble that incorporates the observations while retaining the dynamical information carried by these limited forecast particles.

Existing ensemble filters differ in how they translate a finite forecast ensemble into prior information for the analysis update.
Ensemble Kalman filter (EnKF) methods use sample means, covariances, and state--observation cross-covariances to construct moment-based corrections~\citep{evensen1994enkf,houtekamer1998enkf,hunt2007letkf}, supported by localization and inflation in high dimensions~\citep{houtekamer2016review,bannister2017review}.
Although small ensembles produce rank-deficient and noisy sample covariances, non-asymptotic analysis shows that accurate ensemble Kalman updates can be achieved when the prior covariance has moderate effective dimension or approximate sparsity~\citep{alghattas2024nonasymptotic}.
Nevertheless, moment-based updates remain limited in capturing general nonlinear, non-Gaussian conditioning~\citep{houtekamer2016review}.

To represent non-Gaussian posterior structures, sample-based Bayesian filters operate directly on likelihood-weighted forecast ensembles.
Bootstrap particle filters (BPF) weight forecast particles by the observation likelihood and resample~\citep{gordon1993bootstrap,doucet2001smc}, while the ensemble transform particle filter (ETPF) converts the weighted ensemble into equally weighted analysis particles through deterministic transport~\citep{reich2013etpf,acevedo2017secondorder}.
Maximum mean discrepancy (MMD) provides a kernel-based discrepancy measure for distribution matching and has been used to construct gradient flows that transport distributions toward prescribed targets~\citep{arbel2019mmdflow}. 
In Bayesian filtering, the ensemble transport filter (EnTranF) instead employs MMD as an optimization objective to learn a transport map, matching the transformed forecast ensemble to a reference posterior approximation represented by likelihood-weighted forecast particles~\citep{zeng2026ensembletransport}.
For these sample-based Bayesian updates, ensemble coverage and the concentration of likelihood weights determine the empirical posterior information supplied to the analysis.

In high-dimensional problems, weights tend to concentrate and thus result in weight degeneracy~\citep{snyder2008obstacles}.
Particle-flow methods mitigate the degeneracy issue by moving particles continuously toward the posterior through pseudo-time dynamics.
Likelihood-homotopy methods define a path from forecast to posterior distributions~\citep{daum2011particleflow}, while Stein variational gradient descent (SVGD) constructs kernel-based interacting particle updates that decrease the Kullback--Leibler (KL) divergence through a velocity field constrained to a reproducing kernel Hilbert space (RKHS)~\citep{liu2016svgd}.
Building on this variational transport perspective, the mapping particle filter (MPF) extends RKHS-based particle transport to sequential Bayesian filtering, evolving forecast particles toward the posterior through a sequence of mappings driven by KL divergence minimization~\citep{pulido2019mapping}.
Subsequent particle flow filtering developments address high-dimensional applications through covariance preconditioning and matrix-valued kernels~\citep{hu2021pff}, with further implementations in atmospheric models~\citep{hu2024pffdart}.
The variational Fokker--Planck framework further provides a unified perspective on particle-flow constructions through different choices of drift and diffusion~\citep{subrahmanya2025vfp}.
For implementations that require a forecast score, however, this quantity must be obtained from a density approximation such as a Gaussian model or a kernel density estimate.

Recent advances in generative modeling have inspired filtering methods that learn or estimate the scores and vector fields driving particle motion.
Learning-based approaches train neural networks to approximate filtering or predictive scores for reverse-time diffusion~\citep{bao2023scorefilter,Li2025SOAD} and annealed Langevin sampling~\citep{ding2024ssls}.
Training-free alternatives construct these fields directly from forecast particles.
The ensemble score filter (EnSF) estimates scores of Gaussian-perturbed forecasts by Monte Carlo~\citep{bao2024ensf}, while the ensemble flow filter (EnFF) estimates a marginal flow field and adds observation guidance~\citep{transue2025enff}.
Extensions of EnSF refine the posterior score iteratively~\citep{zhang2026iensf}, address partial observations through regression~\citep{xiong2026ensflr}, or perform the analysis in a learned latent space~\citep{si2025latentensf,xiao2026ldensf}.
For implicit observation models, the ensemble controlled-flow filter (EnCF)
learns an observation-dependent control through adjoint matching~\citep{li2026encf}.

Taken together, ensemble methods use finite forecast samples in different ways: particle filters reweight particles, ensemble Kalman methods use sample moments, and score-based methods estimate a forecast score.
In the small-ensemble regime ($N \ll d$), both routes face a common vulnerability: limited sample coverage leaves relevant regions of state space poorly sampled and cross-variable dependence weakly resolved, while parametric or kernel-based density and score reconstructions introduce distributional bias and smoothing artifacts.
When observations favor states in poorly sampled regions, such as during abrupt regime transitions or unmodeled shocks, inaccuracies in this prior representation can substantially distort the resulting posterior approximation.
This raises a fundamental question of how to construct analysis updates that remain responsive to observational information without unduly amplifying errors in the forecast-prior representation.

To address this challenge, we seek an analysis formulation with controlled sensitivity to inaccuracies in the finite-ensemble forecast reference. 
In the variational characterization of Bayesian analysis, the posterior minimizes the expected negative log-likelihood regularized by the KL divergence to the forecast prior.
Generalized Bayesian and variational inference decouple these two terms, allowing the loss and the discrepancy to be chosen separately~\citep{bissiri2016general,knoblauch2019gvi}.
In particular, \citet{wild2023deepensembles} studied generalized variational inference over probability measures using Wasserstein gradient flows, including objectives regularized by squared MMD and their associated particle dynamics.
For ensemble assimilation, this variational perspective makes the discrepancy to the empirical forecast measure an explicit design  choice. 
We adopt energy distance (ED) as a soft forecast regularizer while retaining the expected negative log-likelihood as the observation loss. 
Computable directly from pairwise sample distances and equivalent to an MMD with a distance-induced kernel~\citep{sejdinovic2013equivalence}, ED allows analysis mass to extend beyond the support of the forecast ensemble.
Moreover, the resulting ideal analysis operator is non-expansive with respect to forecast-reference perturbations in energy distance, providing a quantitative stability guarantee. 
Although replacing KL generally changes the analysis target away from the exact Bayesian posterior, the ED formulation yields a well-posed variational update under mild regularity conditions (Section~\ref{sec:gva}).

Beyond the stability of the ideal analysis target, practical ensemble assimilation also requires effective propagation of sparse observational information. 
When likelihood gradients act only on observed coordinates, updating unobserved state variables requires cross-variable coupling. 
We therefore combine the reference-stable ED analysis objective with prior-informed particle transport.

Our contributions are twofold:
\begin{enumerate}
    \item \emph{Generalized variational ED analysis and particle realization.} Building on generalized variational inference, we formulate sequential ensemble analysis by balancing observation loss against an energy-distance penalty to the empirical forecast measure.
    Under mild regularity assumptions on the observation likelihood, we establish well-posedness of the analysis objective and prove that the ideal ED analysis operator is non-expansive with respect to forecast-reference perturbations in energy distance, whereas Bayesian conditioning can amplify such perturbations.
    For practical implementation, we derive its interacting-particle realization, EDFlow.
    We further characterize the ideal analysis target's sensitivity to forecast reference perturbations, and numerical experiments have shown advantages of EDFlow in small-ensemble regimes when compared with existing Bayesian ensemble filters.

    \item \emph{Prior-informed transport for sparse nonlinear observations.} For sparse nonlinear observations, we develop two preconditioned variants, covariance-preconditioned EDFlow-M and kernel-aggregated EDFlow-MK, to transfer sparse observational information to unobserved coordinates while retaining the empirical ED objective.
    We also examine ED analysis in latent coordinates defined by a pretrained encoder--decoder pair, enabling a direct comparison of full-state reconstruction accuracy and analysis cost between physical- and latent-space formulations.
\end{enumerate}

We evaluate the proposed methods on four groups of benchmarks: static inverse problems in one and two dimensions, double-well tracking with forced switches, Lorenz--96 shock recovery, and sparse nonlinear assimilation in a Kuramoto--Sivashinsky system.
The remainder of the paper is organized as follows.
\Cref{sec:gva} introduces the variational ED analysis objective and establishes its forecast-reference stability properties.
\Cref{sec:implementation} develops EDFlow, its covariance-preconditioned and kernel-aggregated variants, and the latent-coordinate implementation.
\Cref{sec:experiments} presents the numerical experiments, and \cref{sec:discussion} concludes with a discussion of the findings and future directions.

\section{Energy-distance variational analysis}
\label{sec:gva}
In this section, we formulate ensemble analysis by balancing observational fit against a soft energy-distance penalty to the forecast distribution, define the population and empirical-reference analysis targets, and establish bounds for reference perturbations and approximate realization. All the proofs are deferred to \cref{app:ed-analysis-proof} for simplicity.

\subsection{Problem setup and Bayesian filtering}
\label{subsec:gva-filtering}

We consider sequential state estimation for the nonlinear state-space model
\begin{equation}
\begin{aligned}
x_t &= \Psi_t(x_{t-1})+\eta_t,\\
y_t &= \mathcal H_t(x_t)+\xi_t,
\end{aligned}
\label{eq:state-space-model}
\end{equation}
where $x_t\in\R^d$ denotes the latent state, $y_t\in\R^m$ the observation, $\Psi_t$ the state-transition map, $\mathcal H_t$ the observation map, and $\eta_t$ and $\xi_t$ the process and observation noise, respectively.

In Bayesian filtering, the analysis distribution conditioned on observations $y_{1:t}$ is
\begin{equation}
\pi_{t,\mathrm B}^{\mathrm a}
=\mathcal L(x_t\mid y_{1:t}),
\label{eq:filtering-law}
\end{equation}
where $\mathcal L(x_t\mid y_{1:t})$ denotes the conditional law of $x_t$ given $y_{1:t}$.
The filtering recursion alternates between forecast propagation and observational conditioning.
Given an analysis law $\pi_{t-1}^{\mathrm a}$, the state-transition model gives the forecast law
\begin{equation}
\pi_t^{\mathrm f}(\dd x)
=\int p(\dd x\mid x')\pi_{t-1}^{\mathrm a}(\dd x'),
\label{eq:forecast-law}
\end{equation}
where $p(\dd x\mid x')$ denotes the state-transition probability kernel.
The Bayesian likelihood update of this forecast law is
\begin{equation}
\frac{p(y_t\mid x)\pi_t^{\mathrm f}(\dd x)}
{\int p(y_t\mid u)\pi_t^{\mathrm f}(\dd u)}.
\label{eq:analysis-recursion}
\end{equation}
When $\pi_{t-1}^{\mathrm a}
=\pi_{t-1,\mathrm B}^{\mathrm a}$,
this update coincides with
$\pi_{t,\mathrm B}^{\mathrm a}$ in
\cref{eq:filtering-law}, recovering the standard Bayesian filtering recursion.

For general nonlinear models, the integrals in \cref{eq:forecast-law,eq:analysis-recursion} require numerical approximation~\citep[Chapter~7]{sarkka2013bayesian}.
Since the transition model can still be simulated forward, propagating the previous analysis ensemble generates $N$ equally weighted forecast particles $\{x_t^{\mathrm f,j}\}_{j=1}^N$.
At each analysis cycle, the forecast information is represented by the finite ensemble, together with the current observation $y_t$.
An ensemble analysis can therefore be viewed as a mapping
\begin{equation}
\bigl(\{x_t^{\mathrm f,j}\}_{j=1}^N,y_t\bigr)
\quad\mapsto\quad
\pi_{t,N}^{\mathrm a},
\label{eq:ensemble-analysis-map}
\end{equation}
where $\pi_{t,N}^{\mathrm a}$ denotes the analysis distribution constructed from the finite forecast ensemble.

\subsection{Generalized variational formulation}
\label{subsec:gva-objective}

When $\pi_t^{\mathrm f}=\mathcal L(x_t\mid y_{1:t-1})$, the Bayesian
filtering update in \cref{eq:analysis-recursion} admits the variational
characterization
\begin{equation}
\pi_{t,\mathrm B}^{\mathrm a}\in\argmin_{\mu\in\Pcal(\R^d)}
\left\{\int\Phi_t(x)\mu(\dd x)+\KL(\mu~\|~\pi_t^{\mathrm f})\right\},
\label{eq:bayes-kl-filtering-objective}
\end{equation}
where $\Pcal(\R^d)$ denotes the space of Borel probability measures on $\R^d$, and the observation loss is the negative log-likelihood
\begin{equation}\label{eq:obs-loss}
\Phi_t(x)=-\log p(y_t\mid x).
\end{equation}
This variational form separates observational fit, measured by the expected loss, from forecast fidelity, enforced by the KL divergence with respect to the forecast law.

Generalized Bayesian and variational inference decouple these two terms so that the loss and the discrepancy can be chosen independently~\citep{bissiri2016general,knoblauch2019gvi}.
In the context of filtering, this perspective has motivated $\beta$-divergence observation losses within sequential Monte Carlo (SMC)~\citep{boustati2020generalized}, weighted-likelihood updates for outlier-robust Kalman filtering~\citep{duranmartin2024wolf}, and 
generalized variational constructions for robust nonlinear, non-Bayesian updates~\citep{fritsch2023robust}.

Here we retain the negative log-likelihood as the observation loss and choose the forecast discrepancy to accommodate a finite empirical reference.
Following the measure-space ensemble formulation~\citep{wild2023deepensembles}, we consider
\begin{equation}
\pi_{t,\mathcal D}^{\mathrm a}\in\argmin_{\mu\in\Pcal(\R^d)}\left\{\int\Phi_t(x)\mu(\dd x)+\mathcal D_t(\mu,\pi_t^{\mathrm f})\right\},
\label{eq:gva-filtering-objective}
\end{equation}
where the discrepancy $\mathcal D_t$  penalizes departure from the forecast reference and absorbs the regularization weight.
The choice of $\mathcal D_t$ governs how forecast fidelity is enforced and generally changes the resulting analysis law.

For a finite forecast ensemble, we take its empirical measure
\begin{equation}
\widehat\pi_{t,N}^{\mathrm f}=\frac{1}{N}\sum_{j=1}^N
\delta_{x_t^{\mathrm f,j}}
\label{eq:empirical-forecast-general}
\end{equation}
as the forecast reference, giving
\begin{equation}
\pi_{t,\mathcal D,N}^{\mathrm a}\in\argmin_{\mu\in\Pcal(\R^d)}\left\{\int\Phi_t(x)\mu(\dd x)+\mathcal D_t(\mu,\widehat\pi_{t,N}^{\mathrm f})\right\}.
\label{eq:finite-ensemble-gva-objective}
\end{equation}
Taking $\mathcal D_t(\mu,\widehat\pi_{t,N}^{\mathrm f})=\KL(\mu~\|~\widehat\pi_{t,N}^{\mathrm f})$ in \cref{eq:finite-ensemble-gva-objective} requires $\mu\ll\widehat\pi_{t,N}^{\mathrm f}$ for the divergence to be finite, which restricts the support of every admissible analysis law to the forecast-particle locations.
Using a reconstructed forecast density as the reference removes this support restriction, but the resulting negative log-density term can strongly penalize analysis mass in low-density regions favored by observations.
We therefore seek a discrepancy that accepts the empirical forecast measure directly while allowing analysis mass beyond its support.

\subsection{Energy-distance objective and reference stability}
\label{sec:ed-regularization}
\label{subsec:ed-objective}
Energy distance meets both requirements by measuring departure directly through expectations of pairwise distances.
It is well-defined for empirical reference measures whose support differs from that of the candidate analysis law, requires no density or score reconstruction, and admits an explicit sample-based form.
We therefore use energy distance to encode forecast fidelity in \cref{eq:gva-filtering-objective}.

For a metric $\rho$ of strong negative type and probability laws $\mu,\nu$ with finite first moments with respect to $\rho$, the squared energy distance is defined by
\begin{equation}
\begin{aligned}
 \ED_{\rho}^2(\mu,\nu)&=2\iint\rho(x,u)\mu(\dd x)\nu(\dd u)-\iint\rho(x,x')\mu(\dd x)\mu(\dd x')-\iint\rho(u,u')\nu(\dd u)\nu(\dd u').
\label{eq:energy-distance-definition}
\end{aligned}
\end{equation}
Throughout this work, we set $\rho(x,u)=\lVert x-u\rVert$ as the Euclidean distance in $\R^d$, which is of strong negative type and thus ensures that $\ED_\rho$ separates laws in the stated moment class.
Energy distance also admits an MMD representation through distance-induced kernels~\citep{sejdinovic2013equivalence}, connecting the present formulation to MMD-regularized ensemble objectives~\citep{wild2023deepensembles}.
The corresponding kernel representation is given in \cref{app:ed-rkhs}.

To specify the domain of the analysis problem, we define the finite-first-moment space and the admissible analysis class by
\begin{equation}
\begin{aligned}
\Pcal_1(\R^d)
&\coloneq\left\{\mu\in\Pcal(\R^d)\mid\int\lVert x\rVert\,\mu(\dd x)<\infty\right\},\\
\Pcal_{1,\Phi_t}(\R^d)
&\coloneq\left\{\mu\in\Pcal_1(\R^d)\mid\int|\Phi_t(x)|\,\mu(\dd x)<\infty\right\}.
\end{aligned}
\label{eq:admissible-class}
\end{equation}
For a forecast reference $\pi_t^{\mathrm f}\in\Pcal_1(\R^d)$ and a regularization weight $\gamma_t>0$, we choose the forecast regularizer
\begin{equation}
\mathcal D_t(\mu,\pi_t^{\mathrm f})
=\frac{\gamma_t}{2}\operatorname{ED}_{\rho}^2(\mu,\pi_t^{\mathrm f}),
\label{eq:ed-regularizer-choice}
\end{equation}
which yields the energy-distance analysis objective and target
\begin{equation}
\begin{aligned}
\pi_{t,\mathrm{ED}}^{\mathrm a}\in\argmin_{\mu\in\Pcal_{1,\Phi_t}(\R^d)}\mathcal F_t(\mu)\quad \quad
\mathcal F_t(\mu)=\int\Phi_t(x)\mu(\dd x)+\frac{\gamma_t}{2}\operatorname{ED}_{\rho}^2(\mu,\pi_t^{\mathrm f}).
\end{aligned}
\label{eq:ed-analysis-objective}
\end{equation}
Here, we introduce a coefficient $\gamma_t>0$ to balance their contributions since the energy-distance penalty and the observation loss generally carry different scales.
For a fixed state normalization and loss convention, larger values of $\gamma_t$ place greater emphasis on forecast fidelity, whereas smaller values give greater weight to observational fit.

It can be shown that \cref{eq:ed-analysis-objective} admits a unique minimizer for every forecast reference $\pi_t^{\mathrm f}\in\Pcal_1(\R^d)$ whenever $\Phi_t$ is lower semicontinuous and bounded below. Formally, we have the following result.

\begin{proposition}[Well-posedness]
\label{prop:ed-wellposedness}
Let $\rho(x,u)=\lVert x-u\rVert$ and fix $\gamma>0$.
Assume that $\Phi:\R^d\to\R$ is lower semicontinuous and bounded below.
For each $\nu\in\Pcal_1(\R^d)$, define
\begin{equation}\label{eq:F_nu-def}
\mathcal F_\nu(\mu)=\int\Phi\dd\mu+\frac{\gamma}{2}\ED_{\rho}^2(\mu,\nu),\qquad\mu\in\Pcal_{1,\Phi}(\R^d).
\end{equation}
Then $\mathcal F_\nu$ has a unique minimizer $\mu_\nu^*$.
Moreover, for every $\mu\in\Pcal_{1,\Phi}(\R^d)$,
\begin{equation}
\mathcal F_\nu(\mu)-\mathcal F_\nu(\mu_\nu^*)
\geq
\frac{\gamma}{2}
\operatorname{ED}_{\rho}^2(\mu,\mu_\nu^*).
\label{eq:appendix-ed-quadratic-growth}
\end{equation}
\end{proposition}

Let $\nu_N\in\Pcal_1(\R^d)$ denote the forecast reference, which in the
ensemble setting is the empirical measure $\widehat\pi_{t,N}^{\mathrm f}$.
For an equally weighted $N$-particle ensemble, define the admissible particle class and its minimum empirical-reference objective value by
\begin{equation}
\begin{aligned}
\Pcal_N^{\mathrm{eq}}(\R^d)\coloneqq\left\{\frac{1}{N}\sum_{i=1}^N\delta_{z_i}\mid z_i\in\R^d\right\},\qquad f_N^*\coloneqq\min_{\mu\in\Pcal_N^{\mathrm{eq}}(\R^d)}\mathcal F_{\nu_N}(\mu),
\end{aligned}
\label{eq:ed-equal-weight-optimum}
\end{equation}
where the attainment of the minimum in $\Pcal_N^{\mathrm{eq}}(\R^d)$ can be shown in a similar way.
\begin{proposition}[Attainment of the finite-particle optimum]
\label{lem:ed-finite-particle-attainment}
Under the assumptions of \cref{prop:ed-wellposedness}, for $\nu_N\in\mathcal P_1(\R^d)$, $\mathcal F_{\nu_N}(\mu)$ admits a minimizer in $\Pcal_N^{\mathrm{eq}}(\R^d)$.
\end{proposition}

Since the forecast reference in ensemble assimilation is perturbed by finite-sample error, we introduce the following proposition to compare how the ED and Bayesian analysis targets respond to perturbations of the forecast reference.

\begin{proposition}[Forecast-reference sensitivity]
\label{prop:ed-main-reference-stability}
Let $\rho(x,u)=\lVert x-u\rVert$ and fix $\gamma>0$.
Assume that the likelihood $L_y:\R^d\to(0,\infty)$ is continuous and bounded, with
$L_y(x)\propto p(y\mid x)$ and a proportionality constant independent of $x$.
Set $\Phi_y=-\log L_y$ and define
\begin{equation}
m_y=\inf_{x\in\R^d}L_y(x),\qquad M_y=\sup_{x\in\R^d}L_y(x),\qquad
\kappa_y=
\begin{cases}
M_y/m_y,&m_y>0,\\
+\infty,&m_y=0.
\end{cases}
\label{eq:likelihood-contrast}
\end{equation}
For each forecast reference $\nu\in\Pcal_1(\R^d)$, the Bayesian analysis target
\begin{equation}
\mathcal B_y(\nu)=\argmin_{\mu\in\Pcal_{1,\Phi_y}(\R^d)}\left\{\int\Phi_y\dd\mu+\KL(\mu~\|~\nu)\right\}
\label{eq:bayesian-analysis-operator}
\end{equation}
and the ED analysis target
\begin{equation}
\mathcal A_{y,\gamma}(\nu)=\argmin_{\mu\in\Pcal_{1,\Phi_y}(\R^d)}\left\{\int\Phi_y\dd\mu+\frac{\gamma}{2}\ED_{\rho}^2(\mu,\nu)\right\}
\label{eq:ed-analysis-operator}
\end{equation}
are uniquely defined. For any $\nu_1,\nu_2\in\Pcal_1(\R^d)$,
\begin{equation}
\ED_{\rho}\left(\mathcal A_{y,\gamma}(\nu_1),\mathcal A_{y,\gamma}(\nu_2)\right)\le\ED_{\rho}(\nu_1,\nu_2),
\label{eq:ed-main-reference-stability}
\end{equation}
whereas
\begin{equation}
\sup_{\substack{
\nu_1,\nu_2\in\Pcal_1(\R^d)\\
\nu_1\ne\nu_2}}
\frac{\ED_\rho\bigl(\mathcal B_y(\nu_1),\mathcal B_y(\nu_2)\bigr)}
     {\ED_\rho(\nu_1,\nu_2)}
\geq \kappa_y \geq 1.
\label{eq:bayes-reference-sensitivity}
\end{equation}
If $L_y$ is constant, the Bayesian update is the identity and the supremum equals $\kappa_y=1$. 
For nonconstant $L_y$, we have $\kappa_y>1$. When $m_y=0$, the amplification ratio is unbounded over $\Pcal_1(\R^d)$.
\end{proposition}

In the setting of \cref{prop:ed-main-reference-stability}, we also obtain the following single-step sampling error bounds for empirical forecast references.

\begin{proposition}[Finite-sample reference bounds]
\label{cor:ed-finite-sample-bounds}
Under the assumptions and notation of \cref{prop:ed-main-reference-stability}, let $\nu\in\Pcal_1(\R^d)$ and $X_1,\ldots,X_N\overset{\mathrm{i.i.d.}}{\sim}\nu$.
Set $\nu_N=N^{-1}\sum_{i=1}^N\delta_{X_i}$.
For independent random variables $X$ and $X'$ with law $\nu$,
\begin{equation}
\E\left[\ED_{\rho}^2\bigl(\mathcal A_{y,\gamma}(\nu_N),\mathcal A_{y,\gamma}(\nu)\bigr)\right]
\le
\frac{\E\lVert X-X'\rVert}{N}.
\label{eq:ed-finite-sample-bound}
\end{equation}
If, additionally, $m_y>0$, then
\begin{equation}
\E\left[\ED_{\rho}^2\bigl(\mathcal B_y(\nu_N),\mathcal B_y(\nu)\bigr)\right]\le\frac{2\kappa_y^2}{N}\E\lVert X-U\rVert,
\label{eq:bayes-finite-sample-bound}
\end{equation}
where $X\sim\nu$ and $U\sim\mathcal B_y(\nu)$ are independent.
\end{proposition}
The bounds in \cref{eq:ed-finite-sample-bound,eq:bayes-finite-sample-bound} quantify forecast-sampling error for a single analysis step with independent and identically distributed forecast particles.
This comparison concerns upper bounds, whereas actual expected errors depend on the forecast law and the observation likelihood.

In practice, a finite-particle filter produces an approximate analysis law $\widehat\mu_{N,K}$ rather than the exact empirical-reference minimizer $\mathcal A_{y,\gamma}(\nu_N)$, for instance after $K$ numerical flow steps.
The next corollary bounds the total energy-distance error of any such approximate analysis relative to the population-reference target $\mathcal A_{y,\gamma}(\nu)$ in terms of its objective gap and the forecast-reference error.

\begin{corollary}[Analysis-approximation bound]
\label{cor:ed-analysis-approximation}
\label{cor:ed-main-realization}
\label{thm:ed-oracle-decomposition}
Under the assumptions and notation of \cref{prop:ed-main-reference-stability}, assume that $\Phi_y\colon\R^d\to\R$ is lower semicontinuous and bounded below.
Let $\nu,\nu_N\in\Pcal_1(\R^d)$, where $\nu_N$ is an arbitrary approximation of $\nu$, and let $\widehat\mu_{N,K}\in\Pcal_{1,\Phi_y}(\R^d)$.
Write $\mu_N^*=\mathcal A_{y,\gamma}(\nu_N)$ and define the objective gap
\begin{equation}
\varepsilon_{N,K}
\coloneq\mathcal F_{\nu_N}(\widehat\mu_{N,K})
-\mathcal F_{\nu_N}(\mu_N^*)\geq 0,
\label{eq:ed-main-realization-gap}
\end{equation}
where $\mathcal F$ follows the definition in \cref{eq:F_nu-def}. Then
\begin{equation}
\operatorname{ED}_{\rho}\bigl(\widehat\mu_{N,K},\mathcal A_{y,\gamma}(\nu)\bigr)
\leq\sqrt{\frac{2\varepsilon_{N,K}}{\gamma}}
+\operatorname{ED}_{\rho}(\nu_N,\nu).
\label{eq:ed-main-realization-bound}
\end{equation}
\end{corollary}
\begin{proof}
    The proof is completed immediately by the triangle inequality and then applying \cref{eq:appendix-ed-quadratic-growth,eq:ed-main-reference-stability}.
\end{proof}

\section{EDFlow and prior-informed transport}
\label{sec:implementation}
\label{subsec:ed-particle-implementation}
In this section, we derive EDFlow, an interacting-particle realization of the energy-distance analysis objective driven by observation drift, forecast attraction, and mutual repulsion, develop forecast-informed and latent-coordinate transport mechanisms for sparse observations, and unify these variants within a single numerical algorithm.

\subsection{Particle dynamics and transport geometry}
\label{subsec:empirical-regularizer}

To realize the empirical-reference version of \cref{eq:ed-analysis-objective}, we represent the candidate analysis by $N$ equally weighted particles at $z_1,\ldots,z_N\in\R^d$.
Up to multiplication by $N$ and an additive constant depending only on the forecast ensemble, the resulting finite-particle objective is
\begin{equation}
 \mathcal F_{t,N}(z_1,\ldots,z_N)
 =\sum_{i=1}^N\Phi_t(z_i)
 +\frac{\gamma_t}{N}\sum_{i,j=1}^N
 \left(
   \lVert z_i-x_t^{\mathrm f,j}\rVert
   -\frac12\lVert z_i-z_j\rVert
 \right).
\label{eq:empirical-ed-objective}
\end{equation}
The cross-ensemble distances penalize departure from the forecast particles, whereas the negative within-analysis distances oppose particle concentration.

To compute the particle updates, we assume that the observation loss $\Phi_t$ and its gradient can be evaluated at the analysis particles.
At configurations where the pairwise distances are differentiable, differentiating \cref{eq:empirical-ed-objective} with respect to each particle position gives the scaled negative-gradient direction
\begin{equation}
\begin{aligned}
 g_i\coloneqq-\gamma_t^{-1}\nabla_{z_i}\mathcal F_{t,N}=\gamma_t^{-1}\nabla\log p(y_t\mid z_i)
 -\frac1N\sum_{j=1}^N
   \nabla_{z_i}\rho(z_i,x_t^{\mathrm f,j})
 +\frac1N\sum_{j=1}^N
   \nabla_{z_i}\rho(z_i,z_j).
\end{aligned}
\label{eq:ed-particle-flow}
\end{equation}
Since the diagonal terms $\rho(z_i,z_i)=0$ vanish identically, the $j=i$ self-interaction contributes zero.
The three terms in \cref{eq:ed-particle-flow} act as observation drift, forecast attraction, and analysis-particle repulsion, respectively.
For numerical computation, distance forces are regularized as
\begin{equation}
 \nabla_z\rho_\epsilon(z,u)
 =\frac{z-u}{\sqrt{\lVert z-u\rVert^2+\epsilon^2}},
\end{equation}
with a parameter $\epsilon>0$, the regularized force remains well defined even when particles coincide.

For a fixed choice of analysis coordinates and objective, the particle flow variants evolve according to
\begin{equation}
    \frac{\dd z_i}{\dd\tau}=f_i(z_1,\dots,z_N), \qquad z_i(0)=x_t^{\mathrm f,i},
\end{equation}
by following the flow direction $f_i$, and they differ only in the choice of the function $f_i$.
Here, $\tau$ denotes artificial analysis time and the forecast particles remain fixed throughout the analysis cycle.
The step count $K$ and step size $\Delta\tau$ control the finite-time numerical realization.

The basic version (denoted as EDFlow itself) sets the flow direction $f_i^{\rm base}=g_i$ as defined in \cref{eq:ed-particle-flow}.
At the distribution level, the base EDFlow is a particle realization of the Wasserstein-2 gradient flow of the ED objective, with the empirical forecast reference and a rescaled analysis time \citep{chen2024gradientflows}.
Alternative transport actions, including matrix preconditioning and kernel aggregation, act on the same particle field in \cref{eq:ed-particle-flow} while leaving the ED objective and its distributional minimizers unchanged.
For self-adjoint positive-definite transport operators, the continuous-time flow formally dissipates the objective under suitable regularity conditions.
The general operator formulation, the energy-dissipation identity, and the conditions for a gradient-flow interpretation are developed in \cref{app:ed-transport-interpretation}.

To incorporate forecast correlations and combine directions across particles, we introduce two structured transport actions on the common field \cref{eq:ed-particle-flow}.
EDFlow-M applies a forecast-derived covariance preconditioner $M_t$ to each direction, giving $f_i^{\rm M}=M_tg_i$.
Here, $M_t$ denotes the transport matrix used by the corresponding variant; its construction may include covariance localization and normalization.

Kernel aggregation instead combines the directions of different particles, as in related particle-flow constructions \citep{pulido2019mapping,hu2021pff}.
For the moving empirical measure $\mu=N^{-1}\sum_{i=1}^N\delta_{z_i}$, we define
\begin{equation}
 (\mathcal K_{\mu,t}g)(x)=\int K_t(x,z)g(z)\mu(\dd z)=\frac1N\sum_{j=1}^N K_t(x,z_j)g_j,
\label{eq:kernel-transport-operator}
\end{equation}
where $g(z_j)=g_j$ at each particle location and $K_t$ is a symmetric positive-semidefinite scalar or matrix-valued kernel, with scalar kernels acting identically on each coordinate.
EDFlow-MK first aggregates the particle directions through $\mathcal K_{\mu,t}$ and then applies $M_t$, following the ordering used by \citet{hu2021pff}, to obtain $f_i^{\rm MK}=M_t(\mathcal K_{\mu,t}g)(z_i)$.

\subsection{Structured transport for sparse observations}
\label{subsec:sparse-observation-updates}

For componentwise sparse observations, let $O$ and $U$ denote the observed and unobserved coordinate sets, respectively, and partition the state as $x=(x_O,x_U)$.
When the observation likelihood depends only on $x_O$, the likelihood gradient satisfies
\begin{equation}
\ell_t(x)\coloneq\nabla_x\log p(y_t\mid x)
=
\begin{pmatrix}
\ell_{t,O}(x_O)\\
0
\end{pmatrix}.
\label{eq:sparse-likelihood-score}
\end{equation}
Consequently, the likelihood contribution to base EDFlow is confined to observed coordinates, whereas forecast attraction and particle repulsion act on the full state.
Although these interactions also move unobserved coordinates, they do not explicitly transfer observation-driven corrections across coordinates.

A similar structure arises in the ensemble score filter (EnSF)~\citep{bao2024ensf}.
At diffusion time $r\in[0,1]$, EnSF constructs an approximate analysis score by adding a damped likelihood score to the forecast score,
\begin{equation}
\widehat s_{i,r}^{\rm a}(z_i)
=\widehat s_{i,r}^{\rm f}(z_i)
+(1-r)\ell_t(z_i),
\qquad
(\widehat s_{i,r}^{\rm a})_U
=(\widehat s_{i,r}^{\rm f})_U.
\label{eq:sparse-ensf-score}
\end{equation}
Thus, the likelihood guidance acts directly only on observed coordinates.
With a Monte Carlo approximation, observations can indirectly influence the forecast score on unobserved coordinates through changes in the ensemble weights, but this influence may be weak with a small ensemble.
This limitation has motivated EnSF extensions that transfer observed-state increments through ensemble regression or perform analysis in learned latent representations~\citep{xiong2026ensflr,si2025latentensf}.

Motivated by this shared sparse-observation structure, we introduce forecast-covariance transport to couple particle updates across coordinates while preserving the ED analysis objective.
We also consider latent-space analysis as an alternative that propagates observational information through a learned representation.
We develop these two approaches below.

\subsubsection{Localized covariance preconditioning}
\label{sec:preconditioned-edflow}

To exploit cross-coordinate dependence estimated from the forecast ensemble, we construct a covariance-based preconditioner to guide particle transport \citep{hu2021pff}.
Let $\bar x_t^{\mathrm f}=N^{-1}\sum_{j=1}^N x_t^{\mathrm f,j}$ be the forecast mean and let $A_t$ have columns $x_t^{\mathrm f,j}-\bar x_t^{\mathrm f}$.
The empirical forecast covariance is $\widehat P_t=A_tA_t^\top/(N-1)$.

For spatially ordered periodic states, we localize the forecast covariance by tapering to suppress spurious long-range correlations arising from finite-ensemble sampling \citep{hamill2001localization,furrer2007covariance}.
Following the periodic-distance convention \citep{wang2018localization}, let $\delta_c(r,s)=\min\{|r-s|,d-|r-s|\}$.
With an integer localization half-width $0\leq L<d/2$, we adopt the positive-semidefinite periodic triangular taper \citep{chada2026multilevel},
\begin{equation}
T^{(L)}_{rs}
=\left(1-\frac{\delta_c(r,s)}{L+1}\right)_+.
\end{equation}
The localized covariance and the transport matrix are
\begin{equation}
\begin{aligned}
P_t(L)&=\widehat P_t\odot T^{(L)},\\
M_t&=c_t\bigl(P_t(L)+\lambda_t I\bigr),
\qquad c_t>0,\quad \lambda_t\geq0,
\end{aligned}
\label{eq:localized-covariance-preconditioner}
\end{equation}
where $\odot$ denotes the Hadamard (elementwise) product, $c_t$ allows for covariance normalization, and $\lambda_t$ provides optional ridge regularization.
The taper is the Gram matrix of the unit-norm circular shifts of a window with
$L+1$ consecutive ones, so the Schur product theorem gives $P_t(L)\succeq 0$.
A positive ridge makes $M_t$ positive definite.

To see how observation information reaches $U$, we partition
$M_t$ into its observed and unobserved blocks.
The likelihood contribution to EDFlow-M's velocity is
\begin{equation}
v_i^{\rm obs}
=\gamma_t^{-1}M_t\ell_t(z_i)
=\gamma_t^{-1}
\begin{pmatrix}
(M_t)_{OO}\ell_{t,O}(z_{i,O})\\
(M_t)_{UO}\ell_{t,O}(z_{i,O})
\end{pmatrix}.
\label{eq:sparse-edflow-observation-transfer}
\end{equation}
The cross-covariance block $(M_t)_{UO}$ can transfer the likelihood drift to $U$ on the first Euler step, when the two ED distance forces cancel.
At later steps, the full update $M_tg_i$ applies the same transport matrix to the ED forces.
EDFlow-MK first aggregates the particle fields coordinate by coordinate, then applies $M_t$ to transfer the resulting corrections across coordinates.

Localization enters the forecast-covariance transport matrix, while the ED and likelihood fields are computed globally.
The localization widths, normalization factors, and regularization choices used in the numerical experiments are detailed in \cref{app:kse-tuning-configurations}.

\subsubsection{Latent-space transport}
\label{subsec:latent-edflow-method}

Whereas localized covariance preconditioning (\cref{sec:preconditioned-edflow}) preserves the physical-space ED objective and uses online forecast covariances to modify the transport geometry, an alternative is to formulate the variational analysis directly in offline-learned lower-dimensional coordinates.
Given a pretrained autoencoder~\citep{kramer1991nonlinear,hinton2006reducing} with a frozen encoder $E_\theta:\R^d\to\R^q$ and decoder  $D_\theta:\R^q\to\R^d$ ($q<d$), we encode each forecast member as $u_t^{\mathrm f,i}=E_\theta(x_t^{\mathrm f,i})$ to form the latent empirical forecast reference $\widehat\pi_{t,N}^{\mathrm f,u}=N^{-1}\sum_{j=1}^N\delta_{u_t^{\mathrm f,j}}$.
The ED penalty uses Euclidean distance in the chosen latent coordinates.
The well-posedness and reference-stability results in \cref{sec:gva} apply in dimension $q$ under their respective assumptions on the latent loss and forecast law.

Two observation formulations realize cross-coordinate updates in this latent space.
In the decoder-coupled formulation~\citep{peyron2021latentda,melinc2024var}, observations remain in physical space and are evaluated through the decoder. Write $u_i^K$ for the latent code of particle $i$ after $K$ analysis steps.
\begin{equation}
 u_t^{\mathrm f,i}=E_\theta(x_t^{\mathrm f,i}),
 \qquad \widetilde\Phi_t(u)=-\log p\!\left(y_t\mid D_\theta(u)\right),
 \qquad x_t^{\mathrm a,i}=D_\theta(u_i^K).
 \label{eq:latent-edflow-summary}
\end{equation}
Partitioning the decoder output into observed and unobserved components as $D_\theta(u)=\bigl(D_{\theta,O}(u),D_{\theta,U}(u)\bigr)$ and applying the chain rule under the sparse likelihood structure \cref{eq:sparse-likelihood-score} gives the latent likelihood drift
\begin{equation}
 \widetilde\ell_t(u)\coloneqq -\nabla_u\widetilde\Phi_t(u)
 =J_{\theta,O}(u)^\top \ell_{t,O}\!\left(D_{\theta,O}(u)\right),
 \label{eq:latent-decoder-chain-rule}
\end{equation}
where $J_{\theta,O}(u)\in\R^{|O|\times q}$ is the Jacobian of $D_{\theta,O}$ with respect to the latent coordinates, evaluated at $u$.
Unlike the block-sparse physical gradient \cref{eq:sparse-likelihood-score}, the pullback $\widetilde\ell_t(u)$ generally acts across all $q$ latent coordinates. Decoding the terminal ensemble via $x_t^{\mathrm a,i}=D_\theta(u_i^K)$ then transfers the latent corrections nonlinearly to both observed and unobserved physical variables.

Evaluating \cref{eq:latent-decoder-chain-rule}, however, requires backpropagating through $D_\theta$ at every inner analysis step.
In the encoded-observation formulation~\citep{cheng2023generalised,si2025latentensf}, an auxiliary observation encoder $E_\theta^y$ trained jointly with $(E_\theta,D_\theta)$ maps the sparse physical measurement once per cycle into the aligned latent space,
\begin{equation}
 o_t=E_\theta^y(y_t).
 \label{eq:encoded-observation}
\end{equation}
The observation loss is then defined directly on $\R^q$ against $o_t$, so the latent likelihood gradient drives all $q$ latent coordinates without per-step differentiation through $D_\theta$, and a single terminal decode $x_t^{\mathrm a,i}=D_\theta(u_i^K)$ propagates the update to unobserved physical coordinates.

Latent ED analysis evolves particles in $q<d$ dimensions without constructing a physical-space covariance or tuning a localization width.
Physical-space accuracy depends on representation fidelity and, for encoded observations, on state--observation alignment, both of which can deteriorate outside the training distribution.
\subsection{Numerical implementation}
\label{subsec:numerical-implementation}

The numerical realization specifies analysis coordinates, a discrete transport action, and a time integrator.
Each analysis starts from the forecast ensemble in the chosen coordinates.
Let $z_t^{\mathrm f,i}$ be the forecast position of particle $i$ in those coordinates and $z_i^n$ its position after $n$ Euler steps.

In physical space, $z_t^{\mathrm f,i}=x_t^{\mathrm f,i}$ and the loss is $\Phi_t(z)=-\log p(y_t\mid z)$.
For Latent EDFlow in the KSE experiments, let $m_z$ and $s_z$ be the vectors of coordinatewise means and standard deviations of the raw validation-state codes. 
Set $S=\operatorname{diag}(s_z)$.
The standardized forecast position is $z_t^{\mathrm f,i}=S^{-1}(u_t^{\mathrm f,i}-m_z)$, and the standardized observation code is $\tilde o_t=S^{-1}(o_t-m_z)$, with $o_t$ defined in \cref{eq:encoded-observation}.
The Gaussian loss in these working coordinates is
\begin{equation}
\Phi_t(z)=\frac12(z-\tilde o_t)^\top R_z^{-1}(z-\tilde o_t),
\label{eq:latent-edflow-gaussian-loss}
\end{equation}
where the diagonal covariance $R_z$ is specified in~\cref{app:kse-tuning-configurations}.

We obtain $g_i^n$ by evaluating \cref{eq:ed-particle-flow} at the current ensemble, using the forecast particles $z_t^{\mathrm f,j}$, the loss $\Phi_t$, and the regularized distance forces $\nabla_z\rho_\epsilon$.
The transport constructions in Section~\ref{subsec:empirical-regularizer} give the step-$n$ directions
\begin{equation}
f_i^n=
\begin{cases}
g_i^n, & \text{EDFlow and Latent EDFlow},\\
M_t g_i^n, & \text{EDFlow-M},\\
\displaystyle M_t\frac1N\sum_{j=1}^N K_t(z_i^n,z_j^n)g_j^n,
& \text{EDFlow-MK}.
\end{cases}
\label{eq:ed-euler-directions}
\end{equation}
We take $K$ forward Euler steps of size $\Delta\tau$ with
$\gamma_t=\gamma$ across cycles.
The forecast particles and the forecast-derived matrix $M_t$ are fixed within each cycle.
At step $n$, we evaluate all fields and kernel values at $\{z_i^n\}_{i=1}^N$ before advancing the ensemble, as summarized in \cref{alg:ed-flow}.

\begin{algorithm}
\caption{EDFlow}
\label{alg:ed-flow}
\begin{algorithmic}[1]
\FOR{each assimilation cycle $t$}
    \STATE Propagate each analysis particle $x_{t-1}^{\mathrm a,i}$
    to obtain $x_t^{\mathrm f,i}$
    \STATE Set forecast particles $z_t^{\mathrm f,i}$ and observation loss $\Phi_t$
    in physical or standardized latent coordinates
    \STATE Initialize $z_i^0\leftarrow z_t^{\mathrm f,i}$ for all $i$.
    Construct $M_t$ for EDFlow-M and EDFlow-MK
    \FOR{$n=0,\dots,K-1$}
        \STATE Evaluate $g_i^n$ by \cref{eq:ed-particle-flow}
        and $f_i^n$ by \cref{eq:ed-euler-directions} for all $i$
        \STATE $z_i^{n+1}\leftarrow z_i^n+\Delta\tau\,f_i^n$,
        $i=1,\dots,N$
    \ENDFOR
    \IF{the analysis is in standardized latent coordinates}
        \STATE Undo standardization: $u_i^K\leftarrow m_z+S z_i^K$ for all $i$
        \STATE Decode: $x_t^{\mathrm a,i}\leftarrow D_\theta(u_i^K)$ for all $i$
    \ELSE
        \STATE Set $x_t^{\mathrm a,i}\leftarrow z_i^K$ for all $i$
    \ENDIF
\ENDFOR
\end{algorithmic}
\end{algorithm}
\section{Numerical Experiments}
\label{sec:experiments}
In this section, we evaluate EDFlow and its transport variants across four benchmarks covering finite-sample target behavior, abrupt regime changes, and high-dimensional sparse assimilation.
The one-dimensional inverse problem examines how prior sampling affects the ED and Bayesian analysis targets and how closely particle ensembles approximate them. 
The two-dimensional inverse problem illustrates how the filters move particles under a nonlinear observation.
The double-well and Lorenz--96 experiments test recovery from unmodeled regime switches and state shocks, with nonlinear observations in the latter.
Finally, the Kuramoto--Sivashinsky equation (KSE) benchmark examines full-state reconstruction from sparse nonlinear observations and compares physical-space and learned latent-coordinate updates in accuracy and analysis cost.


\subsection{Comparison methods}
\label{subsec:comparison-methods}

We compare EDFlow and its transport variants with several established ensemble filtering approaches.
\begin{itemize}
\item We include the bootstrap particle filter (BPF) \cite{gordon1993bootstrap}, the regularized particle filter (RPF) \cite{musso2001regularised}, the stochastic ensemble Kalman filter (EnKF) \citep{evensen1994enkf,houtekamer1998enkf}, and the local ensemble transform Kalman filter (LETKF) \citep{hunt2007letkf} among our baselines.

\item Stein variational gradient descent (SVGD) transports the forecast particles using the target score $q_t(z)=\nabla_z\log\widehat p_t^{\mathrm f}(z)+\nabla_z\log p(y_t\mid z)$,
where $\widehat p_t^{\mathrm f}$ is the forecast density estimate.
For an ensemble $Z=(z_1,\ldots,z_N)$, the velocity of particle $i$ and its Euler update are \citep{liu2016svgd,pulido2019mapping,hu2021pff}
\[
\begin{aligned}
 f_i^{\mathrm{SVGD}}(Z)
 &=\frac{1}{N}M_t\sum_{j=1}^N
 \left[K_t(z_j,z_i)\,q_t(z_j)+\operatorname{div}_1 K_t(z_j,z_i)\right],\\
 z_i^{m+1}&=z_i^m+\eta f_i^{\mathrm{SVGD}}(Z^m).
\end{aligned}
\]
Here $M_t$ is the transport matrix, $K_t$ is the interaction kernel, and $\operatorname{div}_1$ takes its row-wise divergence in the first argument. Standard SVGD sets $M_t=I_d$ and $K_t=kI_d$ for a scalar kernel $k$, giving $\operatorname{div}_1 K_t=\nabla_1 k$.

Our experiments use several variants of SVGD.
SVGD--Gaussian and SVGD--KDE use a Gaussian fit and a kernel density estimate, respectively, for the forecast density in $q_t$.
SVGD-M and SVGD-MK differ in the transport matrix $M_t$ and the interaction kernel $K_t$.

\item Following \citet{bao2024ensf}, the ensemble score filter (EnSF) starts with Gaussian noise at diffusion time $1$ and integrates toward time $0$ while holding the cycle observation $y_t$ fixed. 
Let $J$ be the number of reverse steps, $\Delta r=1/J$, and $r_j=j\Delta r$. During the step from $r_{j+1}$ to $r_j$, write $r_*$ for the time used to evaluate the coefficients. 
With forward drift rate $f(r)$, diffusion amplitude $g(r)$, and forecast-score estimate $\widehat s^{\mathrm f}_{i,r}$, the reverse drift and update are
\[
\begin{aligned}
 f_i^{\mathrm{EnSF}}(r,z)
 &=g^2(r)\big[\widehat s^{\mathrm f}_{i,r}(z)+(1-r)\nabla_z\log p(y_t\mid z)\big]-f(r)z,\\
 z_i(r_j)
 &=z_i(r_{j+1})+\Delta r\, f_i^{\mathrm{EnSF}}(r_*,z_i(r_{j+1}))
   +g(r_*)\sqrt{\Delta r}\,\xi_{i,j}.
\end{aligned}
\]
Here $j=J-1,\ldots,0$, $r_*\in\{r_j,r_{j+1}\}$, and the $\xi_{i,j}$ are independent standard Gaussian vectors.

In KSE, EnSF-LR-localized updates observed coordinates and transfers their increments by local regression \citep{xiong2026ensflr}, whereas Latent-EnSF applies the reverse update in latent coordinates \citep{si2025latentensf}.

\item EDFlow uses the scaled negative gradient $g_i$ in \cref{eq:ed-particle-flow}.
The physical-space Euler updates use directions $f_i=g_i$ (EDFlow), $f_i=M_tg_i$ (EDFlow-M), or $f_i=M_t(\mathcal K_{\mu,t}g)(z_i)$ (EDFlow-MK). The last construction aggregates directions across particles before applying the covariance preconditioner $M_t$.
Latent EDFlow evaluates the ED objective in encoded coordinates.
\end{itemize}

For the three cyclic-filter experiments, numerical parameters, including step sizes and localization widths where applicable, are selected on three development trajectories and frozen before evaluation on 20 trajectories at each tested ensemble size.
Comparisons are paired across methods, sharing the same truth trajectory, observations, and initial ensemble within each run.
Experiment-specific settings are given in \cref{app:experimental-details}.

\subsection{Evaluation metrics}

To quantitatively compare the performance on the cyclic-filter experiments, we introduce the following metrics to evaluate the distance from the reference state $x_t^\dagger$ for each cycle $t$:
\begin{itemize}
    \item The root-mean-square error (RMSE),
    \begin{equation}\label{eq:experiment-rmse}
        \operatorname{RMSE}_t=\left[
        \frac{1}{d}\sum_{r=1}^d(\bar x_{t,r}^{\mathrm a}-x_{t,r}^{\dagger})^2
        \right]^{1/2},
    \end{equation}
    where $\bar x_t^{\rm a}=(\bar x_{t,r}^{\rm a})_{r=1}^d=N^{-1}\sum_i x_t^{\mathrm{a},i}$ is the mean of the ensemble $\{x_t^{\mathrm{a},i}\}_{i=1}^N$. Lower values of RMSE indicate higher accuracy.
    \item The ensemble spread and the dispersion ratio (SR),
    \begin{equation}
        \operatorname{spread}_t=\left[\frac{1}{(N-1)d}\sum_{r=1}^d\sum_{i=1}^N(x_{t,r}^{\mathrm a,i}-\bar x_{t,r}^{\rm a})^2\right]^{1/2},
        \qquad
        \operatorname{SR}_t=\frac{\operatorname{spread}_t}{\operatorname{RMSE}_t}.
        \label{eq:experiment-spread-rmse}
    \end{equation}
The spread measures ensemble dispersion. An SR close to 1 indicates
that the ensemble spread and the RMSE of the ensemble mean are of
comparable magnitude.
    \item The coordinate-averaged continuous ranked probability score (CRPS),
    \begin{equation}    \operatorname{CRPS}_t=\frac1d\sum_{r=1}^d\left[\frac1N\sum_{i=1}^N\left|x_{t,r}^{\mathrm a,i}-x_{t,r}^{\dagger}\right|-\frac{1}{2N^2}\sum_{i,j=1}^N\left|x_{t,r}^{\mathrm a,i}-x_{t,r}^{\mathrm a,j}\right|\right].
        \label{eq:experiment-crps}
    \end{equation}
    CRPS evaluates marginal distributional accuracy using a proper scoring rule, and lower values indicate better performance~\citep{gneiting2007proper}.
\end{itemize}
For time-window summaries in the result tables, cyclewise RMSE, spread, and CRPS are first averaged over the evaluation window within each trajectory and then aggregated across seeds.
By contrast, the tabulated SR is computed within each run as the ratio of the window-mean spread to the window-mean RMSE and then aggregated across seeds, which differs from averaging the cyclewise $\operatorname{SR}_t$.
Figure and table captions indicate when results are reported with a sample standard deviation (SD).

\subsection{Finite-sample sensitivity and target realization}
\label{subsec:experiment-static-inverse}

To measure the effect of prior sampling, we first compare the ED and Bayesian analysis targets computed from the empirical prior $\nu_N$ with their respective targets computed from the true prior $\nu$.
We then assess how closely the particle ensembles produced by EDFlow and BPF approximate their respective targets.

\paragraph{One-dimensional inverse problem.}
The true prior $\nu$ for the scalar state $X$ is a two-component Gaussian mixture,
\begin{equation}
\nu=0.8\mathcal N(-1.5,0.5^2)+0.2\mathcal N(1.5,0.5^2).
\label{eq:finite-prior-1d-setup}
\end{equation}
We form the empirical prior $\nu_N=N^{-1}\sum_{j=1}^N\delta_{X_j}$ from $N$ independent draws $X_1,\ldots,X_N$ from $\nu$.
The observation is a noisy measurement of this state,
\begin{equation}
Y=X+\eta,\qquad \eta\sim\mathcal N(0,R),
\label{eq:finite-prior-1d-observation}
\end{equation}
where $\eta$ is independent of $X$. We fix the measured value at $y=1$ and take $R=0.25$.

\begin{figure}
    \centering
    \includegraphics[width=\textwidth]{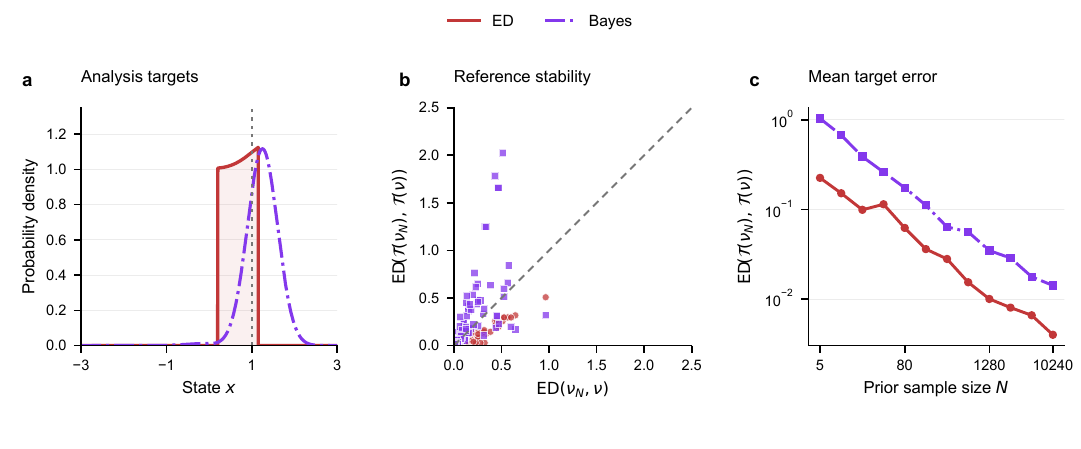}
\caption{Target sensitivity in the one-dimensional inverse problem.
(a) Target densities under the true prior $\nu$; the vertical line marks $y=1$.
(b) Target error $\ED(\mathcal T(\nu_N),\mathcal T(\nu))$ versus prior error $\ED(\nu_N,\nu)$ for each sampled ensemble. 
(c) Mean target error over ten independent ensembles per $N$.
Here $\mathcal T$ denotes the ED update $\mathcal A_{y,\gamma}$ or the Bayesian update $\mathcal B_y$.}
    \label{fig:finite-prior-1d-targets}
\end{figure}

For the empirical prior $\nu_N$, the Bayesian posterior simply reweights the sampled states:
\begin{equation}
\mu_{\mathrm B,N}=\mathcal B_y(\nu_N)
=\sum_{j=1}^Nw_j\delta_{X_j},
\qquad w_j\propto\exp[-2(X_j-1)^2],\qquad \sum_{j=1}^Nw_j=1.
\label{eq:finite-prior-1d-bayes}
\end{equation}
The ED analysis instead balances the observation loss against the energy distance from the prior. With $\gamma=2$, the exact ED target $\mu_N^*=\mathcal A_{y,\gamma}(\nu_N)$ has cumulative distribution function (CDF)
\begin{equation}
F_N^*(x)=\operatorname{clip}_{[0,1]}\!\left(G_N(x)+x-1\right),
\qquad
G_N(x)=\frac1N\sum_{j=1}^{N}\mathbf 1_{\{X_j\le x\}}.
\label{eq:finite-prior-1d-ed-cdf}
\end{equation}
Here $G_N$ is the fraction of prior samples at or below $x$, and clipping truncates the result to $[0,1]$.
The ED target can place mass between and beyond the sampled states. 
Applying the same two updates to the true prior $\nu$ gives the true-prior targets in \cref{fig:finite-prior-1d-targets}a. 
These targets are distinct and serve as references for their respective methods.

We apply both updates to the same prior ensembles at each sample size.
Let $\mathcal T$ denote either the ED update $\mathcal A_{y,\gamma}$ or the Bayesian update $\mathcal B_y$. 
For each update, we measure the target error $\ED(\mathcal T(\nu_N),\mathcal T(\nu))$.
The ED results agree with the non-expansiveness bound in \cref{prop:ed-main-reference-stability}.
Bayesian conditioning often amplifies the prior error (\cref{fig:finite-prior-1d-targets}b).

\begin{figure}
    \centering
    \includegraphics[width=\textwidth]{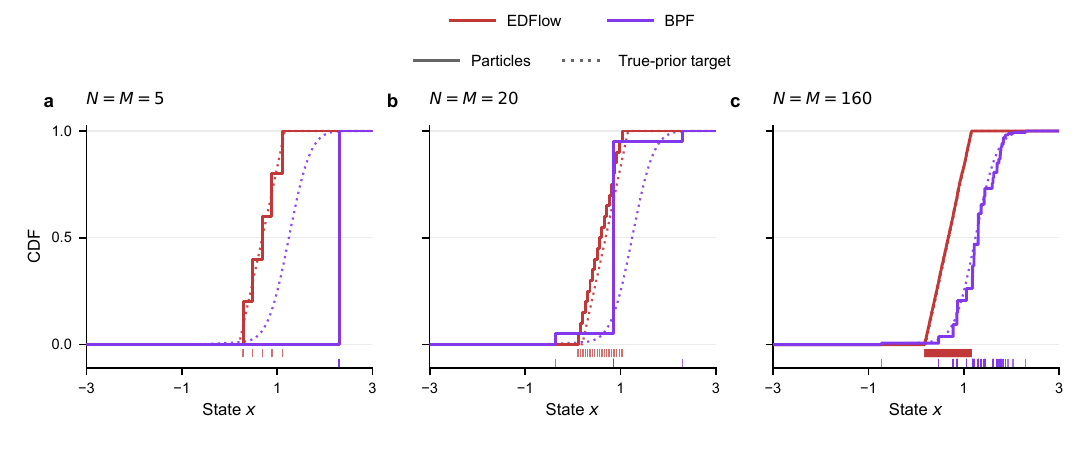}
\caption{{Particle CDFs in the 1D inverse problem.}
The upper and lower rows of tick marks show EDFlow and BPF particles, respectively. 
Here $N$ is the number of prior samples and $M$ is the number of
output particles. All three panels use $M=N$.}
    \label{fig:finite-prior-1d-realizations}
\end{figure}

We compare EDFlow and BPF using the same prior samples.
BPF resamples the weighted empirical prior, so every output particle stays at one of the original sample locations. EDFlow moves particles to approximate its ED target.
\Cref{fig:finite-prior-1d-realizations} compares the empirical CDF of the EDFlow particles with the CDF of $\mathcal A_{y,\gamma}(\nu)$ and the empirical CDF of the BPF particles with the CDF of $\mathcal B_y(\nu)$.

\begin{figure}
    \centering
    \includegraphics[width=\textwidth]{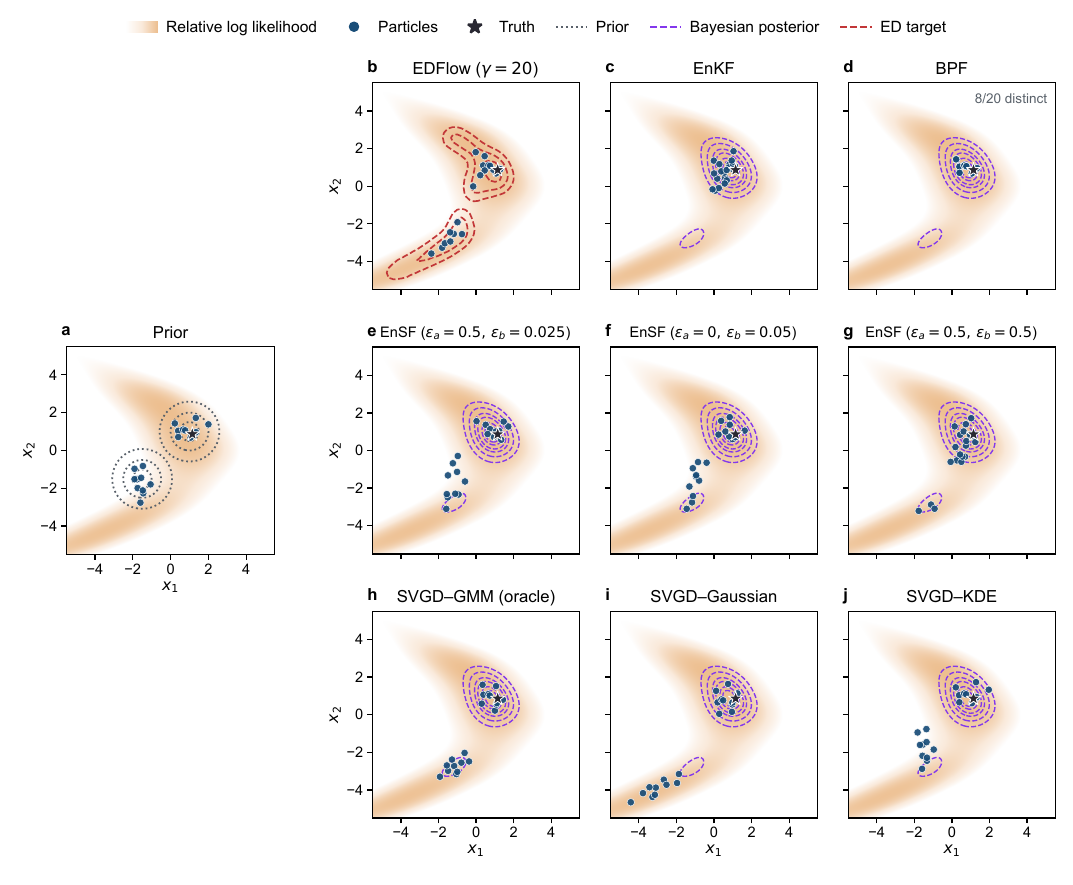}
    \caption{Two-dimensional particle analyses after one update.
The background shows log likelihood relative to its grid maximum.
Panel (a) shows the prior, (b) compares EDFlow particles with the grid-based ED target, and (c)--(j) compare filter outputs with the Bayesian posterior. Both targets use the true prior.}
    \label{fig:static-inverse-filter-update-n20}
\end{figure}

\paragraph{Two-dimensional inverse problem.}
We compare single-update analysis ensembles for a nonlinear observation.
The forecast law is
\begin{equation}
\pi^{\mathrm{f}}
=
\frac{1}{2}\mathcal{N}\!\left((-1.5,-1.5),0.5^2 I\right)
+
\frac{1}{2}\mathcal{N}\!\left((1,1),0.5^2 I\right),
\label{eq:static-inverse-prior}
\end{equation}
and the nonlinear observation map is
\begin{equation}
h(x_1,x_2)
=
\begin{pmatrix}
x_1+0.25x_2^2\\
\sin(x_2)+0.2x_1
\end{pmatrix},
\qquad
y=h(x^\dagger)+\eta,\quad \eta\sim\mathcal{N}(0,0.5^2 I).
\label{eq:static-inverse-observation}
\end{equation}
We draw the truth $x^\dagger$ and the forecast ensemble of $N=20$ particles from $\pi^{\mathrm f}$. All methods share this ensemble and observation.
The Gaussian mixture model (GMM) oracle, denoted by SVGD--GMM, evaluates its forecast score from the known two-component prior $\pi^{\mathrm f}$.
In \cref{fig:static-inverse-filter-update-n20}, EDFlow with $\gamma=20$ moves particles along both high-likelihood branches. BPF retains eight distinct forecast locations after resampling.

\subsection{Double-well regime switching}
\label{subsec:experiment-doublewell}

The double-well benchmark tests how filters balance two competing demands across ensemble sizes: recovering quickly when an abrupt, unmodeled regime switch moves the truth into the opposite well, and tracking the state stably within a well between switches.

The one-dimensional double-well dynamics are given by
\begin{equation}
\dd X_t
=
-V'(X_t)\,\dd t
+
\beta\,\dd W_t,
\qquad
V(x)=(x^2-1)^2,
\label{eq:double-well-sde}
\end{equation}
where $W_t$ is a standard Brownian motion and $\beta=0.2$.
The potential has two stable wells at $x=-1$ and $x=1$, separated by an unstable barrier at $x=0$.
The truth is generated by an Euler--Maruyama discretization of \cref{eq:double-well-sde} with step size $\Delta t=0.1$,
\begin{equation}
X_{n+1}
=
X_n
-4X_n(X_n^2-1)\Delta t
+
\beta\sqrt{\Delta t}\,\eta_n,
\qquad
\eta_n\sim\mathcal{N}(0,1),
\label{eq:double-well-discrete}
\end{equation}
with forced switches at $t=n\Delta t\in\{4,8,12,16\}$.
At each switch, we reset the truth to $-1$ if its value after the model step is nonnegative and to $+1$ otherwise. 
These switches are unmodeled in the filter, so forecast particles evolve purely under \cref{eq:double-well-discrete}.

We consider two observation models,
\begin{equation}
y_n = h(X_n)+\xi_n,
\qquad
\xi_n\sim\mathcal{N}(0,R),
\label{eq:double-well-observation}
\end{equation}
with $h(x)=x$ and $R=0.1$ in the linear setting, and $h(x)=\tanh(x)$ and $R=0.01$ in the nonlinear setting.
We compare EDFlow, EnSF, EnKF, SVGD, and RPF at $N=5,20,1000$ over 200 assimilation cycles ($t\in[0,20]$).
For each observation model and ensemble size, hyperparameters are tuned on a development window containing the first forced switch and then held fixed for evaluation.

\begin{table}
\centering
\footnotesize
\setlength{\tabcolsep}{2pt}
\caption{Double-well results over 200 assimilation cycles.
Entries show mean $\pm$ SD across 20 trajectories.
Bold and underlining mark the lowest and second-lowest mean RMSE and CRPS, respectively, for each observation model and ensemble size.}
\label{tab:double-well-mean-rmse}
\newcommand{\dwstat}[2]{\shortstack{$#1$\\[1pt]{\scriptsize$\pm #2$}}}
\resizebox{0.85\linewidth}{!}{%
\begin{tabular}{@{}l*{3}{ccc}@{}}
\toprule
\multirow{2}{*}{Method}
& \multicolumn{3}{c}{$N=5$}
& \multicolumn{3}{c}{$N=20$}
& \multicolumn{3}{c}{$N=1000$} \\
\cmidrule(lr){2-4}
\cmidrule(lr){5-7}
\cmidrule(l){8-10}
& RMSE & CRPS & SR
& RMSE & CRPS & SR
& RMSE & CRPS & SR \\
\midrule
\multicolumn{10}{@{}l}{\textbf{Linear observations}} \\
\addlinespace[2pt]
RPF &
  \dwstat{0.8386}{0.0885} & \dwstat{0.8070}{0.0858} & \dwstat{0.186}{0.030} &
  \dwstat{0.3561}{0.0733} & \dwstat{0.3277}{0.0714} & \dwstat{0.506}{0.134} &
  \dwstat{0.2906}{0.0208} & \dwstat{0.2622}{0.0204} & \dwstat{0.350}{0.027} \\
\addlinespace[2pt]
EnKF &
  \dwstat{0.1432}{0.0151} & \dwstat{0.1202}{0.0142} & \dwstat{1.082}{0.108} &
  \dwstat{0.1380}{0.0096} & \dwstat{0.1159}{0.0081} & \dwstat{0.974}{0.068} &
  \dwstat{0.1333}{0.0065} & \dwstat{0.1031}{0.0050} & \dwstat{1.300}{0.073} \\
\addlinespace[2pt]
SVGD &
  \dwstat{\underline{0.1425}}{0.0062} & \dwstat{\underline{0.1160}}{0.0047} & \dwstat{1.264}{0.053} &
  \dwstat{\underline{0.1314}}{0.0104} & \dwstat{\underline{0.0984}}{0.0092} & \dwstat{1.534}{0.323} &
  \dwstat{\mathbf{0.1049}}{0.0057} & \dwstat{\mathbf{0.0711}}{0.0034} & \dwstat{2.298}{0.118} \\
\addlinespace[2pt]
EnSF &
  \dwstat{0.1788}{0.0082} & \dwstat{0.1406}{0.0055} & \dwstat{0.960}{0.055} &
  \dwstat{0.1687}{0.0088} & \dwstat{0.1251}{0.0063} & \dwstat{1.067}{0.057} &
  \dwstat{0.1663}{0.0085} & \dwstat{0.1204}{0.0060} & \dwstat{1.094}{0.055} \\
\addlinespace[2pt]
EDFlow &
  \dwstat{\mathbf{0.1168}}{0.0090} & \dwstat{\mathbf{0.0902}}{0.0079} & \dwstat{0.783}{0.050} &
  \dwstat{\mathbf{0.1132}}{0.0087} & \dwstat{\mathbf{0.0838}}{0.0076} & \dwstat{0.809}{0.055} &
  \dwstat{\underline{0.1123}}{0.0087} & \dwstat{\underline{0.0822}}{0.0076} & \dwstat{0.804}{0.054} \\
\midrule
\multicolumn{10}{@{}l}{\textbf{Nonlinear observations}} \\
\addlinespace[2pt]
RPF &
  \dwstat{0.7895}{0.0047} & \dwstat{0.7807}{0.0044} & \dwstat{0.048}{0.001} &
  \dwstat{0.7494}{0.0056} & \dwstat{0.7379}{0.0053} & \dwstat{0.086}{0.002} &
  \dwstat{0.3860}{0.0172} & \dwstat{0.3707}{0.0173} & \dwstat{0.178}{0.009} \\
\addlinespace[2pt]
EnKF &
  \dwstat{0.0985}{0.0091} & \dwstat{0.0819}{0.0089} & \dwstat{1.112}{0.108} &
  \dwstat{0.0884}{0.0039} & \dwstat{0.0715}{0.0029} & \dwstat{1.216}{0.060} &
  \dwstat{0.0871}{0.0037} & \dwstat{0.0695}{0.0027} & \dwstat{1.269}{0.054} \\
\addlinespace[2pt]
SVGD &
  \dwstat{\underline{0.0850}}{0.0037} & \dwstat{\underline{0.0688}}{0.0027} & \dwstat{0.784}{0.031} &
  \dwstat{\underline{0.0835}}{0.0035} & \dwstat{\underline{0.0636}}{0.0025} & \dwstat{0.923}{0.039} &
  \dwstat{\underline{0.0638}}{0.0099} & \dwstat{\underline{0.0474}}{0.0090} & \dwstat{1.801}{0.350} \\
\addlinespace[2pt]
EnSF &
  \dwstat{0.1410}{0.0057} & \dwstat{0.1193}{0.0050} & \dwstat{0.901}{0.044} &
  \dwstat{0.1374}{0.0064} & \dwstat{0.0991}{0.0043} & \dwstat{1.123}{0.058} &
  \dwstat{0.1251}{0.0038} & \dwstat{0.1030}{0.0032} & \dwstat{1.061}{0.030} \\
\addlinespace[2pt]
EDFlow &
  \dwstat{\mathbf{0.0661}}{0.0035} & \dwstat{\mathbf{0.0500}}{0.0029} & \dwstat{1.019}{0.049} &
  \dwstat{\mathbf{0.0644}}{0.0034} & \dwstat{\mathbf{0.0475}}{0.0028} & \dwstat{1.022}{0.054} &
  \dwstat{\mathbf{0.0635}}{0.0034} & \dwstat{\mathbf{0.0462}}{0.0029} & \dwstat{1.028}{0.055} \\
\bottomrule
\end{tabular}
}
\end{table}

The results in \cref{tab:double-well-mean-rmse} separate the small- and large-ensemble regimes.
At $N=5$ and $20$, EDFlow achieves the lowest RMSE and CRPS under both linear and nonlinear observations.
When an unmodeled switch places the observation far outside a sparse forecast ensemble, the soft energy-distance penalty allows analysis particles to move across the barrier toward the observed well without relying on finite-sample density or score reconstruction.
At $N=1000$, by contrast, the forecast ensemble resolves the prior distribution accurately enough for Bayesian updates to become reliable, so SVGD leads under linear observations and nearly matches EDFlow under nonlinear observations.
This crossover across $N$ reflects the structural trade-off analyzed in \cref{sec:gva}.
Energy-distance regularization offers stability when the empirical forecast reference is poorly sampled, whereas exact Bayesian conditioning becomes advantageous once the prior is accurately represented.

\begin{figure}
\centering
\includegraphics[width=0.88\textwidth]{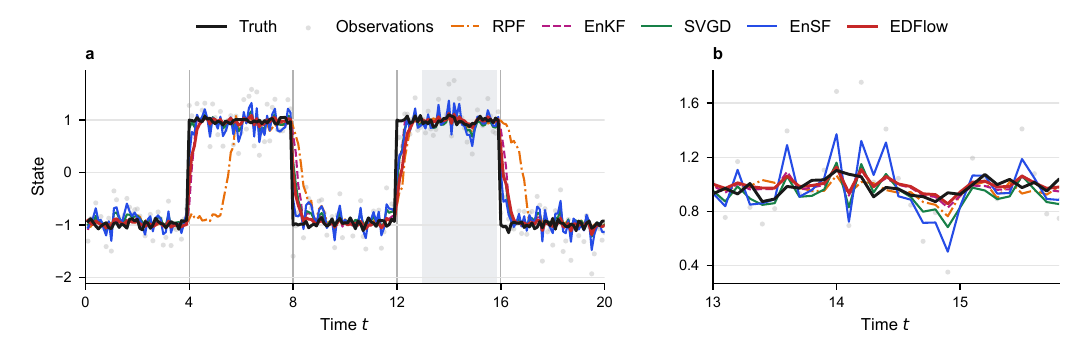}
\caption{Double-well tracking with linear observations at $N=20$, showing the full trajectory (a) and an in-well detail from $t=13.0$ to $15.8$ (b).}
\label{fig:double-well-tracking}
\end{figure}

\Cref{fig:double-well-tracking} illustrates the trade-off between rapid switch recovery and stable within-well tracking at $N=20$.
With few particles, tuning the baselines to cross the barrier quickly often requires stronger inflation or broader smoothing, which heightens finite-sample sensitivity and amplifies observation noise between switches.
In EDFlow, the pull toward the forecast ensemble is bounded, so an observation that differs substantially from the forecast can draw particles across the barrier. 
Between switches, the same pull helps keep the particles in the current well.

\subsection{Lorenz-96 shock recovery}
We next consider data assimilation in the chaotic Lorenz--96 system with $d=40$ state variables~\citep{lorenz1998optimal}.
Let $s$ denote physical model time and $t$ the assimilation-cycle index.
The Lorenz--96 dynamics in physical time are
\begin{equation}
\frac{\dd x_i}{\dd s}
=
\bigl(x_{i+1}-x_{i-2}\bigr)x_{i-1}
-x_i+F,
\qquad
i=1,\ldots,d,
\label{eq:l96-shock-dynamics}
\end{equation}
with $F=8$ and cyclic indexing $x_{i+d}=x_i$.
All state components are observed through
\begin{equation}
y_{t,i}
=
\arctan(x_{t,i})+\xi_{t,i},
\qquad
i=1,\ldots,d,
\qquad
\xi_t\sim\mathcal N(0,\sigma_{\mathrm{obs}}^2 I_d),
\label{eq:l96-shock-observation}
\end{equation}
where $\sigma_{\mathrm{obs}}=0.05$.
We adapt the imperfect model setup of \citet{bao2024ensf} by applying prescribed shocks to the truth trajectory and keeping the forecast dynamics fixed.

We compare EDFlow, EnSF, LETKF, and two SVGD variants over 400 assimilation cycles with $N=20$ ensemble members.
SVGD--Gaussian uses a single Gaussian approximation of the forecast distribution, whereas SVGD--KDE uses a kernel density estimate constructed from the forecast particles.
Parameters are selected using a one-shock development window and held fixed for evaluation.

\begin{figure}
\centering
\includegraphics[width=0.88\textwidth]{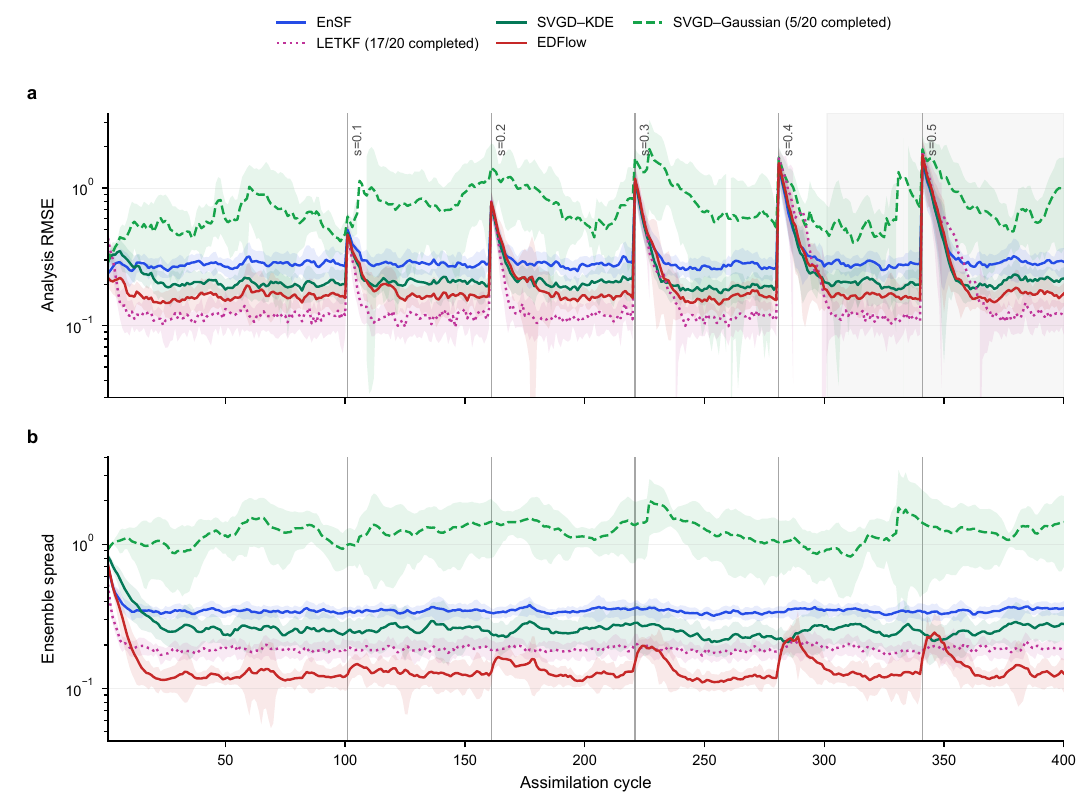}
\caption{Lorenz--96 analysis RMSE (top) and ensemble spread (bottom).
Vertical lines mark shocks to the truth and are labeled with their amplitudes $a_{\mathrm{shock}}$.
At each cycle, curves show the mean across completed trajectories, and bands show the mean $\pm$ one sample SD.}
\label{fig:l96-shock-recovery}
\end{figure}

\begin{table}
\centering\small
\caption{Lorenz--96 results over cycles 301--400. Entries show mean
$\pm$ SD across completed trajectories. Parentheses give the number
of failed trajectories out of 20.
Among methods that completed all 20 trajectories, bold and underlined entries indicate the lowest and second-lowest mean values, respectively, for RMSE and CRPS.}
\label{tab:l96-tail-results}
\begin{tabular}{@{}lccc@{}}
\toprule
Method & RMSE & CRPS & SR \\
\midrule
LETKF (3 failed) & $0.240\pm0.126$ & $0.133\pm0.065$ & $0.897\pm0.249$ \\
SVGD--KDE & $\underline{0.277\pm0.037}$ & $\underline{0.154\pm0.017}$ & $0.933\pm0.121$ \\
SVGD--Gaussian (15 failed) & $0.768\pm0.354$ & $0.341\pm0.127$ & $1.631\pm0.142$ \\
EnSF & $0.345\pm0.033$ & $0.177\pm0.013$ & $1.010\pm0.089$ \\
EDFlow & $\mathbf{0.254}\pm\mathbf{0.038}$ & $\mathbf{0.148}\pm\mathbf{0.017}$ & $0.554\pm0.066$ \\
\bottomrule
\end{tabular}
\end{table}

EDFlow, EnSF, and SVGD--KDE complete all 20 evaluation trajectories, whereas LETKF and SVGD-Gaussian complete 17 and 5, respectively.
Under $\arctan$ saturation and large unmodeled shocks, strong forecast--observation mismatches can push states into flat likelihood regions where localized Gaussian prior and linearization assumptions destabilize, explaining both the failed runs and the higher cross-trajectory variability of LETKF despite its lower mean RMSE on completed trajectories (\cref{tab:l96-tail-results}).
Among the methods completing all 20 runs, EDFlow achieves the lowest mean RMSE and CRPS over the final 100 cycles. 
Moreover, EDFlow is the only filter whose mean spread expands immediately after every shock, scaling with the shock magnitude (\cref{fig:l96-shock-recovery}, bottom).


\subsection{High-dimensional sparse assimilation}
\label{subsec:kse-sparse-assimilation}
We next test full-state reconstruction of the 1024-dimensional periodic Kuramoto--Sivashinsky equation (KSE) from sparse nonlinear observations with only $N=20$ particles.
Let $r$ denote spatial position and $s$ physical model time. 
The field $u(r,s)$ satisfies
\begin{equation}
 \partial_s u+u\,\partial_r u+\partial_{rr}u+\partial_{rrrr}u=0,
 \qquad r\in[0,L_x),
 \qquad u(r+L_x,s)=u(r,s),
\label{eq:kse-dynamics}
\end{equation}
with domain length $L_x=352$. 
Let $s_t$ denote the physical time of assimilation cycle $t$, with $s_t-s_{t-1}=5$.
At each cycle, every eighth grid point is observed through
\begin{equation}
 y_{t,j}=\arctan\!\left(\alpha_{\mathrm{obs}}u(r_{1+8(j-1)},s_t)\right)
 +\xi_{t,j},
 \qquad j=1,\ldots,128,
 \qquad \xi_t\sim\mathcal N(0,0.05^2 I_{128}),
\label{eq:kse-observation}
\end{equation}
where $\alpha_{\mathrm{obs}}=2$.
Over 400 assimilation cycles, we compare six physical-space filters (LETKF, EnSF-LR-localized, SVGD-M, SVGD-MK, EDFlow-M, and EDFlow-MK) and two latent-space filters (Latent EnSF and Latent EDFlow).
Following \citet{hu2021pff}, both SVGD variants adopt a localized Gaussian forecast prior with a closed-form score.
In high-dimensional small-ensemble regimes, isotropic particle-centered Gaussian mixtures suffer from weight concentration and unstable local scores.
Consistent with \citet{hu2021pff}, we find that tuned KDE priors in KSE yield only modest gains for SVGD-MK and SVGD-M.
For SVGD-MK, the mean RMSE over cycles 301--400 decreases from 0.2118 with the Gaussian prior to 0.2076 with the KDE.
For SVGD-M, the number of completed trajectories increases from 15 to 17.
Both latent filters share the same frozen, pretrained coupled variational autoencoder mapping states and observations into a 160-dimensional latent space.

\begin{figure}
\centering
\includegraphics[width=0.88\textwidth]{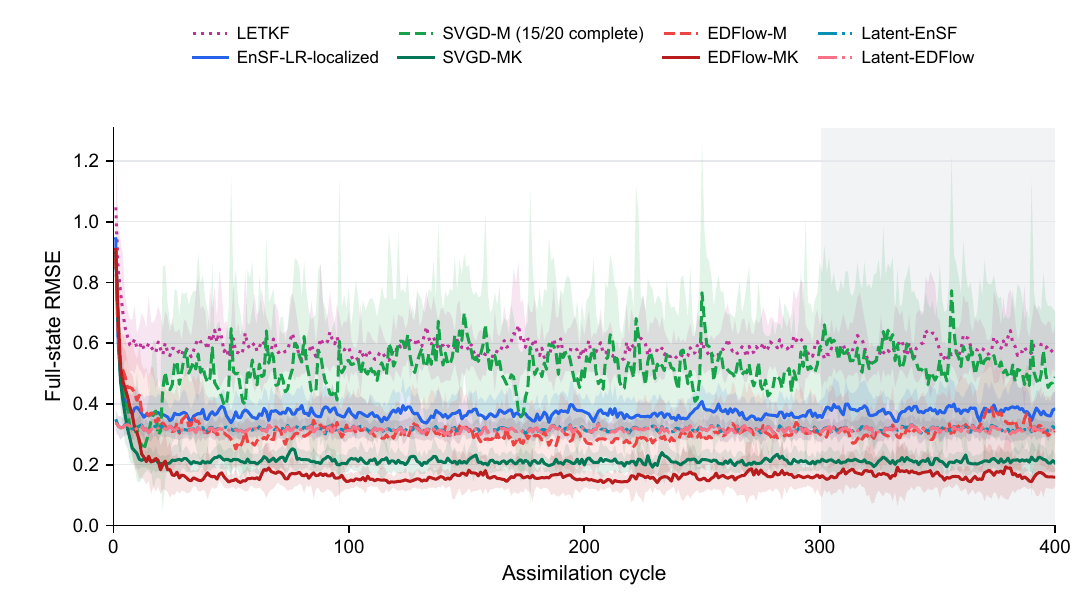}
\caption{KSE full-state analysis RMSE.
Lines show means and bands show $\pm 1$ SD across completed trajectories.}
\label{fig:kse-primary-metrics}
\end{figure}

\begin{table}
\centering\small\setlength{\tabcolsep}{5pt}
\caption{KSE results over cycles 301--400. Entries show mean $\pm$ SD across completed trajectories. }
\label{tab:kse-tail-results}
\begin{tabular}{@{}lccc@{}}
\toprule
Method & RMSE & CRPS & SR \\
\midrule
LETKF & $0.5837\pm0.0128$ & $0.3005\pm0.0043$ & $1.2740\pm0.0281$ \\
SVGD-M (5 failed) & $0.5432\pm0.1146$ & $0.2150\pm0.0652$ & $0.3635\pm0.0810$ \\
SVGD-MK & $\underline{0.2118\pm0.0060}$ & $\underline{0.1071\pm0.0021}$ & $1.7856\pm0.0407$ \\
EnSF-LR-localized & $0.3775\pm0.0128$ & $0.1760\pm0.0053$ & $0.9807\pm0.0273$ \\
EDFlow-M & $0.3174\pm0.0573$ & $0.1368\pm0.0250$ & $0.9179\pm0.1587$ \\
EDFlow-MK & $\mathbf{0.1675}\pm\mathbf{0.0169}$ & $\mathbf{0.0716}\pm\mathbf{0.0053}$ & $1.5470\pm0.1311$ \\
\midrule
Latent EnSF & $0.3170\pm0.0034$ & $0.1702\pm0.0016$ & $0.5877\pm0.0063$ \\
Latent EDFlow & $0.3153\pm0.0033$ & $0.2191\pm0.0018$ & $0.0279\pm0.0003$ \\
\bottomrule
\end{tabular}
\end{table}

\begin{figure}
\centering
\includegraphics[width=0.92\textwidth]{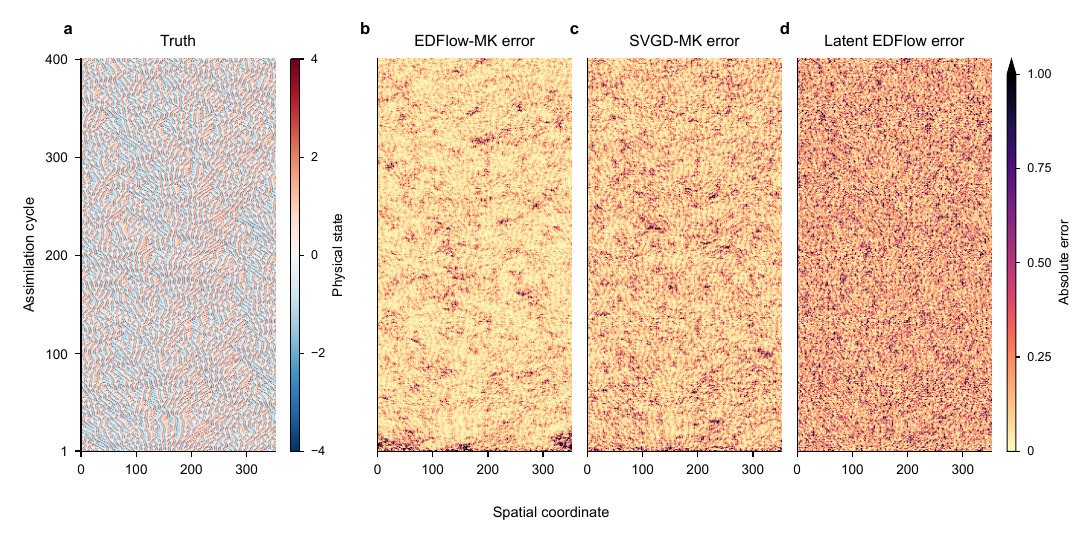}
\caption{KSE truth (a) and absolute analysis-mean errors $|\bar x^{\mathrm a}_{t,r}-x^\dagger_{t,r}|$ for EDFlow-MK (b), SVGD-MK (c), and Latent EDFlow (d) on a shared trajectory. All error panels share a linear color scale from 0 to 1, saturated above 1.}
\label{fig:kse-field-tracking}
\end{figure}

\Cref{fig:kse-primary-metrics} shows the full-state analysis RMSE over all 400 assimilation cycles. 
All filters except SVGD-M (5 failed) complete all 20 evaluation trajectories, and EDFlow-MK achieves the lowest mean RMSE and marginal CRPS over cycles 301--400 (\cref{tab:kse-tail-results}).
The consistent gain from M to MK in both EDFlow and SVGD reflects the statistical role of coordinatewise kernel aggregation when $N \ll d$.
Extrapolating unaggregated per-particle gradients directly through a noisy sample covariance $M_t$ amplifies sampling variance at unobserved grid points.
Averaging particle fields coordinate by coordinate before multiplication by $M_t$ suppresses this variance while avoiding the distance concentration of global scalar kernels in high dimensions.
Because EDFlow-MK and SVGD-MK share the same matrix-kernel transport, their accuracy gap stems directly from how forecast information enters the driving field.
Whereas strongly nonlinear KSE dynamics produce non-Gaussian forecast distributions, the empirical energy-distance gradient enforces forecast fidelity directly from pairwise sample distances without reconstructing or inverting a small-sample forecast precision matrix.
Between the latent methods, Latent EDFlow attains slightly lower mean RMSE than Latent EnSF and ranks third overall behind EDFlow-MK and SVGD-MK.
\Cref{fig:kse-field-tracking} compares the spatiotemporal reconstruction errors of these three lowest-RMSE filters on a shared trajectory, contrasting online covariance transport with offline decoder-mediated reconstruction.

\begin{figure}
\centering
\includegraphics[width=0.88\textwidth]{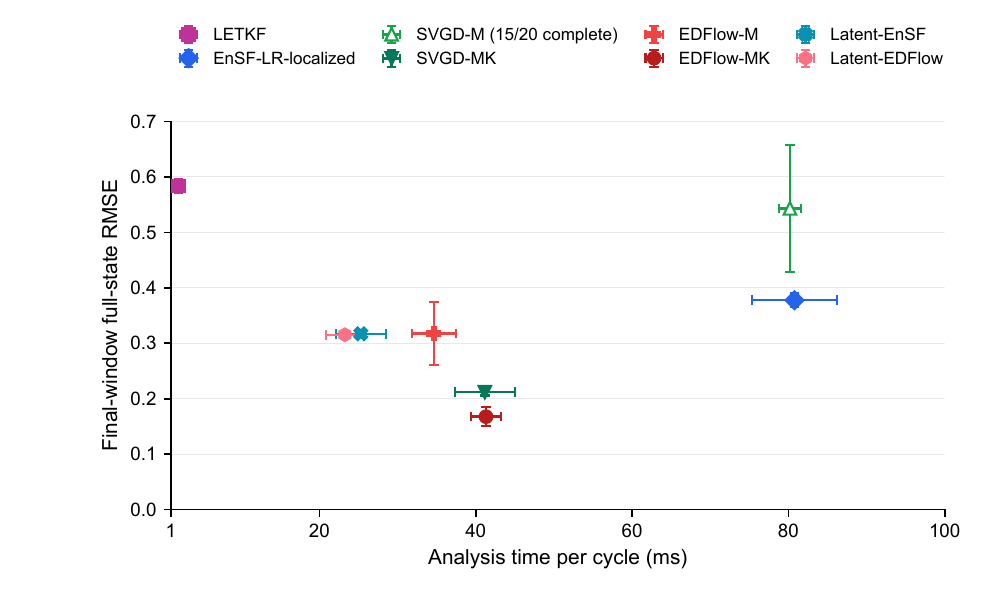}
\caption{{KSE late-window RMSE versus analysis time per cycle.}
Timings were measured in single precision on a Tesla V100 GPU and
include encoding and decoding for the latent filters.
Error bars show $\pm 1$ SD across completed trajectories.}
\label{fig:kse-accuracy-efficiency}
\end{figure}

\Cref{fig:kse-accuracy-efficiency} highlights the computational trade-off between online physical-space transport and offline latent coordinates.
In physical space, EDFlow-MK achieves lower RMSE than SVGD-MK at comparable per-cycle cost.
Even with encoding and decoding included, both latent filters run faster than either physical-space MK method by compressing the inner iterations into the 160-dimensional latent space and avoiding covariance operations.
With identical encoder and decoder costs, Latent EDFlow runs faster than Latent EnSF because its deterministic update uses 50 Euler steps rather than 100 reverse diffusion steps, while achieving slightly lower mean RMSE.

Despite their speed and competitive mean accuracy, both latent filters produce underdispersed ensembles, particularly Latent EDFlow (\cref{tab:kse-tail-results}).
This calibration gap reflects two coupled mechanisms.
First, for Latent EDFlow, deterministic updates toward a single encoded observation $o_t$, reinforced by RMSE-based tuning toward strong contraction, shrink ensemble spread in latent space.
Second, because the pretrained decoder acts as a strong offline manifold prior mapping latent codes directly to coherent physical fields, low RMSE can mask severe uncertainty collapse that remains visible in SR and CRPS.
We also find that observation perturbations alleviate this underdispersion, In a paired sensitivity test on the same 20 KSE trajectories, centered  perturbations of the encoded observations increased the mean spread-to-RMSE ratio from 0.028 to 0.767 for Latent EDFlow and from 0.588 to 0.941 for Latent EnSF.

\begin{figure}
\centering
\includegraphics[width=0.90\textwidth]{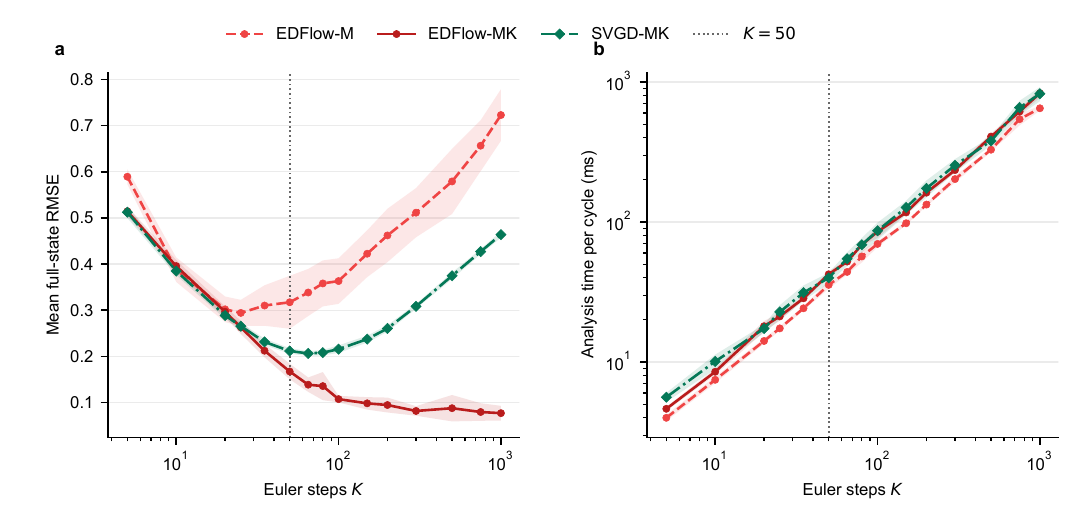}
\caption{{KSE sensitivity to Euler step count $K$.}
Full-state RMSE (a) and analysis time per cycle (b) are averaged over cycles 301--400 within each run. 
Curves and bands show means and $\pm 1$ SD across 20 runs, respectively.
The vertical dotted lines mark \(K=50\), the step count used for all three methods in the main KSE comparison.}
\label{fig:kse-edflow-iteration-diagnostic}
\end{figure}

We vary the number of Euler steps $K$ from 5 to 1000 at fixed step size for each method, thereby extending the particle flow within each analysis cycle (\cref{fig:kse-edflow-iteration-diagnostic}).
EDFlow-MK and SVGD-MK both aggregate directions across particles before applying covariance preconditioning, yet the mean RMSE of EDFlow-MK decreases as $K$ increases up to $300$ and then levels off, while that of SVGD-MK rises beyond $K=65$.
This pattern is consistent with a difference in how the two methods use a small forecast ensemble, EDFlow-MK imposes a soft energy-distance constraint directly through the forecast samples, while additional SVGD-MK steps continue to follow a forecast score estimated from those samples, allowing errors in that score to influence particle motion for longer.
EDFlow-M also exhibits rising RMSE beyond $K=25$ despite using the same form of energy-distance regularization as EDFlow-MK.
Together, these comparisons suggest that both the representation of forecast information and the choice of particle transport affect how much a small-ensemble filter gains from a longer analysis.

\section{Discussion}
\label{sec:discussion}

We have formulated a variational analysis for sequential data assimilation that balances the observation loss against an energy-distance penalty to the empirical forecast measure. 
Its particle implementation, EDFlow, uses forecast samples directly and allows analysis particles to move beyond the forecast support. 
We have shown the ideal update is non-expansive in energy distance under forecast perturbations, whereas Bayesian conditioning can amplify sampling error as seen in the static inverse problem. 
The sequential experiments also illustrate the different roles that a forecast ensemble can play. 
In the double-well and Lorenz--96 tests, EDFlow tracked abrupt changes despite sparse forecast coverage. 
In KSE, localized covariance and kernel aggregation helped propagate corrections to unobserved variables, while latent analysis reduced the cost per cycle.

In many applications, the cost of simulating a high-dimensional system limits the size of the forecast ensemble. 
As the system evolves, such an ensemble may underrepresent some plausible states, particularly during abrupt transitions. 
Finite-ensemble sampling can limit how well forecast uncertainty is represented in both numerical weather prediction and coastal flood forecasting~\citep{leutbecher2019ensemble,nederhoff2024uncertainties}. 
These applications offer natural settings for testing EDFlow when new observations favor states that are poorly represented in the forecast ensemble.

Two open problems arise from this work. 
The first is how to design analysis objectives for small  ensembles that remain stable under forecast sampling error, track the evolving state accurately, and yield calibrated uncertainty over repeated assimilation cycles. 
Our result establishes stability for a single ideal analysis update. 
In sequential filtering, however, each finite-particle analysis determines both the state estimate and the ensemble that the model propagates into the next cycle. 
This motivates exploring objectives beyond the present ED formulation that can respond to abrupt changes while maintaining ensemble spread commensurate with the tracking error. 
The second problem is how to combine EDFlow with Bayesian updating as the ensemble grows.
As larger ensembles better resolve the forecast distribution, a Bayesian update becomes a natural choice. 
One possibility is to use EDFlow to transport particles toward regions favored by the observations and then use their positions as centers of a proposal mixture. With an evaluable proposal density and computable importance weights, this approach could combine the ability of EDFlow to move beyond the sampled forecast support with an importance-sampling correction targeting the Bayesian posterior~\citep{chorin2009implicit,li2017particle}.
\section*{Data availability}
All truth trajectories and observations in this study are synthetically generated.
The codes for data generation, numerical comparisons, and performance visualization will be available in \url{https://github.com/ReL007/EDFlow}.

\section*{Acknowledgements}
Zhuoyuan Li is supported by the Ministry of Education, Singapore, under its funding for the Research Centre of Excellence award to the Institute for Functional Intelligent Materials (Project No. EDUNC-33-18-279-V12-IFIM).
Pingwen Zhang is supported by the National Natural Science Foundation of China (No. 12288101).

\section*{Declaration of generative AI and AI-assisted technologies in the manuscript preparation process}
During the preparation of this manuscript, the authors used ChatGPT to assist with manuscript organization and language editing.
All AI-assisted suggestions were reviewed and revised by the authors, who take full responsibility for the final manuscript.

\clearpage
\appendix

\section{Energy-distance analysis and proofs}
\label{app:ed-analysis-proof}

This part provides the kernel representations and proofs supporting
\cref{sec:gva}.

\subsection{Kernel representations}
\label{app:ed-rkhs}

Let $\rho$ be a metric of strong negative type on $\R^d$, and let $\mu,\nu\in\Pcal(\R^d)$ be probability measures with finite first moments with respect to $\rho$.
Fix an anchor point $x_0\in\R^d$ and define the anchored distance-induced kernel
\begin{equation}
k_{\rho,x_0}(x,u)
=\frac{1}{2}\bigl[\rho(x,x_0)+\rho(u,x_0)-\rho(x,u)\bigr].
\label{eq:anchored-distance-kernel}
\end{equation}
Let $\mathcal H_{k_{\rho,x_0}}$ denote the RKHS of the positive-definite kernel $k_{\rho,x_0}$. The distance--kernel correspondence~\citep{sejdinovic2013equivalence,gretton2012kernel} gives
\begin{equation}
\operatorname{ED}_{\rho}^2(\mu,\nu)
=2\MMD_{k_{\rho,x_0}}^2(\mu,\nu)
=2\left\lVert
\int k_{\rho,x_0}(x,\cdot)\,\mu(\dd x)
-\int k_{\rho,x_0}(x,\cdot)\,\nu(\dd x)
\right\rVert_{\mathcal H_{k_{\rho,x_0}}}^2.
\label{eq:ed-rkhs-equivalence}
\end{equation}
Set $\eta=\mu-\nu$.
Because $\eta(\R^d)=0$, the anchor-dependent terms in \cref{eq:anchored-distance-kernel} integrate to zero against $\eta\otimes\eta$, yielding
\begin{equation}
\operatorname{ED}_{\rho}^2(\mu,\nu)
=\iint k_E(x,u)\,\eta(\dd x)\eta(\dd u),
\qquad
k_E(x,u)\coloneqq -\rho(x,u).
\label{eq:negative-distance-kernel}
\end{equation}
Thus the interaction kernel $k_E$ is conditionally positive definite on zero-mass signed measures, while the anchored kernel \cref{eq:anchored-distance-kernel} supplies a positive-definite RKHS representation without changing the value of $\operatorname{ED}_{\rho}^2$.

Specializing now to the Euclidean metric $\rho(x,u)=\lVert x-u\rVert$ on $\R^d$, the pairwise negative-distance force induced by $k_E$ is bandwidth-free and remains active at large separations.
To carry out the Hilbert-space arguments in the proofs below without carrying the factor of $2$ in \cref{eq:ed-rkhs-equivalence}, we anchor at $x_0=0$ and introduce the rescaled kernel
\begin{equation}
\overline k_0(x,z)
\coloneqq 2k_{\rho,0}(x,z)
=\lVert x\rVert+\lVert z\rVert-\lVert x-z\rVert.
\label{eq:origin-anchored-kernel}
\end{equation}
Since $k_{\rho,0}$ is symmetric and positive definite, $\overline k_0$ uniquely determines a reproducing kernel Hilbert space $\mathcal H_E$ with inner product $\langle\cdot,\cdot\rangle_{\mathcal H_E}$ and induced Hilbert norm $\lVert f\rVert_{\mathcal H_E}=\sqrt{\langle f,f\rangle_{\mathcal H_E}}$.
Let $\varphi(x)\coloneqq\overline k_0(x,\cdot)\in\mathcal H_E$ denote the canonical feature map.
By the reproducing property, $\langle f,\varphi(x)\rangle_{\mathcal H_E}=f(x)$ for every $f\in\mathcal H_E$ and $x\in\R^d$.
In particular, $\langle\varphi(x),\varphi(u)\rangle_{\mathcal H_E}=\overline k_0(x,u)$ and $\lVert\varphi(x)\rVert_{\mathcal H_E}^2=\overline k_0(x,x)=2\lVert x\rVert$.

For $\mu\in\Pcal_1(\R^d)$, write $m_1(\mu)\coloneqq\int\lVert x\rVert\,\mu(\dd x)<\infty$.
Since $\int\lVert\varphi(x)\rVert_{\mathcal H_E}^2\,\mu(\dd x)=2m_1(\mu)<\infty$, the Cauchy--Schwarz inequality gives $\int\lVert\varphi(x)\rVert_{\mathcal H_E}\,\mu(\dd x)\leq\sqrt{2m_1(\mu)}<\infty$, so the kernel mean embedding
\begin{equation}
h_\mu\coloneqq\int_{\R^d}\varphi(x)\,\mu(\dd x)\in\mathcal H_E
\label{eq:kernel-mean-embedding}
\end{equation}
is well-defined as a Bochner integral in $\mathcal H_E$ and satisfies $\langle f,h_\mu\rangle_{\mathcal H_E}=\int f(x)\,\mu(\dd x)$ for every $f\in\mathcal H_E$.
Combining this reproducing identity with \cref{eq:ed-rkhs-equivalence,eq:origin-anchored-kernel} yields the Hilbert-space isometry and pairwise norm identity
\begin{equation}
\begin{aligned}
\lVert h_\mu-h_\nu\rVert_{\mathcal H_E}^2
&=\operatorname{ED}_{\rho}^2(\mu,\nu),\\
\lVert\varphi(x)-\varphi(u)\rVert_{\mathcal H_E}^2
&=2\rho(x,u)
\end{aligned}
\label{eq:proof-energy-isometry}
\end{equation}
for all $\mu,\nu\in\Pcal_1(\R^d)$ and $x,u\in\R^d$, where the second equality follows by taking $\mu=\delta_x$ and $\nu=\delta_u$.
Moreover, the embedding $\mu\mapsto h_\mu$ is affine under mixtures, meaning $h_{(1-s)\mu+s\nu}=(1-s)h_\mu+sh_\nu$ for all $s\in[0,1]$.
Because the Euclidean metric is of strong negative type, $\operatorname{ED}_{\rho}(\mu,\nu)=0$ implies $\mu=\nu$ on $\Pcal_1(\R^d)$~\citep{sejdinovic2013equivalence}.
Consequently, $\mu\mapsto h_\mu$ is injective on $\Pcal_1(\R^d)$, and $\operatorname{ED}_{\rho}(\mu,\nu)=\lVert h_\mu-h_\nu\rVert_{\mathcal H_E}$ defines a metric on $\Pcal_1(\R^d)$ inherited from the Hilbert norm $\lVert\cdot\rVert_{\mathcal H_E}$.

\subsection{Well-posedness}
\label{app:ed-wellposedness}
Throughout this subsection, we take $\rho(x,u)=\lVert x-u\rVert$ on $\R^d$ and employ the rescaled kernel $\overline k_0(x,z)$ as defined in \cref{eq:origin-anchored-kernel}.
For $\mu\in\Pcal(\R^d)$, define its kernel potential and kernel energy by
\begin{equation}
q_\mu(x)\coloneqq\int\overline k_0(x,z)\mu(\dd z),\qquad I(\mu)\coloneqq\iint\overline k_0(x,z)\mu(\dd x)\mu(\dd z).
\label{eq:kernel-potential-energy}
\end{equation}
By the triangle inequality, $\overline k_0$ satisfies
\begin{equation}
0\leq\overline k_0(x,z)
\leq 2\min\{\lVert x\rVert,\lVert z\rVert\}
\label{eq:kernel-pointwise-bounds}
\end{equation}
for all $x,z\in\R^d$.
In particular, $0\leq q_\mu(x)\leq 2\lVert x\rVert<\infty$ for every $x\in\R^d$, whereas $I(\mu)$ may take the value $+\infty$.

The following lemma controls tail probabilities and first moments in terms of $I(\mu)$ and $q_\mu$.

\begin{lemma}[Kernel-energy control]
\label{lem:ed-kernel-energy-control}
There exists a constant $J_d<\infty$ depending on the dimension $d$ such that, for every $\mu\in\Pcal(\R^d)$ and every $R>0$,
\begin{equation}
\mu\bigl(\{x\in\R^d\mid\lVert x\rVert>R\}\bigr)
\leq\sqrt{\frac{J_d I(\mu)}{R}}.
\label{eq:kernel-tail-bound}
\end{equation}
Moreover, if $q_\mu(x)\leq C$ for $\mu$-almost every $x\in\R^d$ for some constant $C<\infty$, then
\begin{equation}
m_1(\mu)\leq J_d C<\infty,
\label{eq:kernel-moment-bound}
\end{equation}
where we write the first moment $m_1(\mu)=\int\lVert x\rVert\mu(\dd x)$.
\end{lemma}

\begin{proof}
By compactness of the unit sphere $\mathbb S^{d-1}$, there exists a finite cover by spherical caps of angular radius $\pi/6$, and by appropriate removal of the overlapping parts, we may obtain a finite Borel partition $S_1,\ldots,S_{J_d}$ of $\mathbb S^{d-1}$ such that $\langle\theta,\omega\rangle\geq 1/2$ whenever $\theta,\omega\in S_j$.
Consequently, we have the disjoint cones $C_j=\{r\theta\mid r>0,\ \theta\in S_j\}$ for $j=1,\ldots,J_d$, which partition $\R^d\setminus\{0\}$.
For any $x$ and $z$ from the same cone, the inequality $\langle x,z\rangle\geq\frac{1}{2}\lVert x\rVert\lVert z\rVert$ yields
\begin{equation}
\lVert x-z\rVert^2
=\lVert x\rVert^2+\lVert z\rVert^2-2\langle x,z\rangle
\leq\lVert x\rVert^2+\lVert z\rVert^2-\lVert x\rVert\lVert z\rVert
\leq\max\{\lVert x\rVert,\lVert z\rVert\}^2,
\label{eq:cone-distance-bound}
\end{equation}
so $\lVert x-z\rVert\leq\max\{\lVert x\rVert,\lVert z\rVert\}$ and hence
\begin{equation}
\overline k_0(x,z)
=\lVert x\rVert+\lVert z\rVert-\lVert x-z\rVert
\geq\min\{\lVert x\rVert,\lVert z\rVert\}.
\label{eq:cone-kernel-lower-bound}
\end{equation}

For $R>0$, set $p_j(R)=\mu\bigl(C_j\cap\{\lVert x\rVert>R\}\bigr)$.
By the nonnegativity of $\overline k_0$, the lower bound \cref{eq:cone-kernel-lower-bound} on each diagonal block $C_j\times C_j$, and the Cauchy--Schwarz inequality,
\begin{equation}
I(\mu)
\geq R\sum_{j=1}^{J_d}p_j(R)^2
\geq\frac{R}{J_d}\left(\sum_{j=1}^{J_d}p_j(R)\right)^2
=\frac{R}{J_d}\mu\bigl(\{\lVert x\rVert>R\}\bigr)^2.
\label{eq:cone-tail-derivation}
\end{equation}
Taking square roots yields \cref{eq:kernel-tail-bound}.

Suppose now that $q_\mu(x)\leq C$ for $\mu$-almost every $x\in\R^d$.
Fix a cone $C_j$ with $\mu(C_j)>0$, and let 
\begin{equation}
s_j=\operatorname*{ess\,sup}_{z\in C_j,\ \mu}\lVert z\rVert\in(0,\infty].
\end{equation}
By definition, we can choose a sequence $\{x_n\}_{n=1}^\infty\subseteq C_j$ such that $q_\mu(x_n)\le C$ and $\lVert x_n\rVert\to s_j$ as $n\to\infty$.
Using the nonnegativity of $\overline k_0$ together with \cref{eq:cone-kernel-lower-bound} gives
\begin{equation}
\int_{C_j}\min\{\lVert x_n\rVert,\lVert z\rVert\}\mu(\dd z)\leq\int_{C_j}\overline k_0(x_n,z)\mu(\dd z)\leq q_\mu(x_n)\leq C.
\label{eq:cone-fatou-step}
\end{equation}
Since $\min\{\lVert x_n\rVert,\lVert z\rVert\}\to\lVert z\rVert$ as $n\to\infty$ for $\mu$-almost every $z\in C_j$, Fatou's lemma yields $\int_{C_j}\lVert z\rVert\,\mu(\dd z)\leq C$.
The same bound holds trivially when $\mu(C_j)=0$.
Summing over $j=1,\ldots,J_d$ gives \cref{eq:kernel-moment-bound}.
\end{proof}

We now prove existence and uniqueness for the energy-distance analysis objective.

\begin{proof}[Proof of \cref{prop:ed-wellposedness}]
By direct calculation, \cref{eq:origin-anchored-kernel,eq:energy-distance-definition} give
\begin{equation}
    \operatorname{ED}_{\rho}^2(\mu,\nu)=I(\mu)+I(\nu)-2\int q_\nu\dd\mu,
\end{equation}
so we may extend $\mathcal F_\nu$ to all of $\Pcal(\R^d)$ by setting
\begin{equation}
\overline{\mathcal F}_\nu(\mu)
=\int V_\nu\dd\mu
+\frac{\gamma}{2}I(\mu)
+\frac{\gamma}{2}I(\nu),
\label{eq:extended-ed-functional}
\end{equation}
where we introduce the shifted potential $V_\nu=\Phi-\gamma q_\nu$.

Set $b=\inf\Phi>-\infty$.
For any $\nu\in\Pcal_1(\R^d)$, integrating \cref{eq:kernel-pointwise-bounds} against $\nu$ yields
\begin{equation}
0\leq q_\nu(x)\leq 2m_1(\nu),
\qquad
0\leq I(\nu)\leq 2m_1(\nu)<\infty.
\label{eq:proof-nu-potential-bounds}
\end{equation}
By the reverse triangle inequality, $|\overline k_0(x,z)-\overline k_0(x',z)|\leq 2\lVert x-x'\rVert$, so $q_\nu$ is $2$-Lipschitz and therefore continuous.
Consequently, the shifted potential $V_\nu=\Phi-\gamma q_\nu$ is lower semicontinuous and satisfies $V_\nu\geq b-2\gamma m_1(\nu)$.
It follows by the nonnegativity of $I(\mu)$ and $I(\nu)$ that $\overline{\mathcal F}_\nu$ is bounded from below. Besides, setting $\mu=\delta_0$ gives
\begin{equation}
\overline{\mathcal F}_\nu(\delta_0)=\Phi(0)+\frac{\gamma}{2}I(\nu)<\infty.
\label{eq:proof-infimum-finite}
\end{equation}
Therefore, $\overline{\mathcal F}_\nu$ admits a finite infimum $m_*\in\R$.

Let $\{\mu_n\}_{n=1}^\infty\subseteq\Pcal(\R^d)$ be a minimizing sequence with $\overline{\mathcal F}_\nu(\mu_n)\to m_*$ as $n\to\infty$, and without loss of generality we may assume that $M=\sup_{n\geq 1}\overline{\mathcal F}_\nu(\mu_n)<\infty$. Since
\begin{equation}
\sup_{n\geq 1}I(\mu_n)=\frac2\gamma\sup_{n\geq 1}\left[\overline{\mathcal F}_\nu(\mu_n)-\int V_\nu\dd\mu_n-\frac\gamma2I(\nu)\right]\leq\frac{2}{\gamma}[M-b+2\gamma m_1(\nu)]
<\infty,
\label{eq:proof-sublevel-energy-bound}
\end{equation}
\cref{lem:ed-kernel-energy-control} gives
\begin{equation}
\sup_{n\geq 1}\mu_n\bigl(\{x\in\R^d\mid\lVert x\rVert>R\}\bigr)
\leq\sqrt{\frac{J_d}{R}\sup_{n\geq 1}I(\mu_n)}
\to 0
\label{eq:proof-uniform-tightness}
\end{equation}
as $R\to\infty$, so the sequence $\{\mu_n\}_{n=1}^\infty$ is uniformly tight.
By Prokhorov's theorem, there exists a subsequence $\{\mu_{n_k}\}_{k=1}^\infty$ converging weakly to $\mu^*\in\Pcal(\R^d)$.
Therefore, the Portmanteau theorem gives
\begin{equation}
    \int V_\nu\dd\mu^*\leq\liminf_{k\to\infty}\int V_\nu\dd\mu_{n_k}\quad\text{and}\quad I(\mu^*)\leq\liminf_{k\to\infty}I(\mu_{n_k}).
\end{equation}
Combining these two lower-semicontinuity bounds gives
\begin{equation}
m_*\leq\overline{\mathcal F}_\nu(\mu^*)\leq\liminf_{k\to\infty}\overline{\mathcal F}_\nu(\mu_{n_k})=m_*,
\label{eq:proof-direct-method-minimizer}
\end{equation}
so $\mu^*$ is a global minimizer of $\overline{\mathcal F}_\nu$ over $\Pcal(\R^d)$.
In particular, a similar computation as in \cref{eq:proof-sublevel-energy-bound} implies $I(\mu^*)<\infty$, and hence $\int V_\nu\dd\mu^*<\infty$. It follows immediately by the lower boundness of $V_\nu$ that $\int|V_\nu|\dd\mu^*<\infty$ as well.

To verify that $\mu^*\in\Pcal_{1,\Phi}(\R^d)$, it suffices to find an upper bound for $q_{\mu^*}(x)$ for $\mu^*$-almost every $x\in\R^d$ by \cref{lem:ed-kernel-energy-control}. Fix $x\in\R^d$ and consider the convex perturbation $\mu_s=(1-s)\mu^*+s\delta_x\in\Pcal(\R^d)$ for $s\in(0,1)$.
By the optimality of $\mu^*$, we have
\begin{equation}
\begin{aligned}
    \overline{\mathcal F}_\nu(\mu_s)-\overline{\mathcal F}_\nu(\mu^*)&=\int V_\nu\dd\mu_s-\int V_\nu\dd\mu^*+\frac\gamma2[I(\mu_s)-I(\mu^*)]\\
    &=-s\int V_\nu\dd\mu^*+s V_\nu(x)\\
    &\hspace{5ex}+\frac\gamma2\left[(-2s+s^2)I(\mu^*)+2s(1-s)q_{\mu^*}(x)+2s^2\|x\|\right]\ge0.
\end{aligned}
\end{equation}
Dividing the inequality by $s$ and taking $s\to0^+$, we obtain
\begin{equation}
V_\nu(x)+\gamma q_{\mu^*}(x)\geq\int V_\nu\,\dd\mu^*+\gamma I(\mu^*),
\qquad \forall x\in\R^d.
\label{eq:proof-euler-lagrange}
\end{equation}
Let $c\in\R$ be the above lower bound.
Since
\begin{equation}
\int\bigl(V_\nu(x)+\gamma q_{\mu^*}(x)-c\bigr)\,\mu^*(\dd x)
=\int V_\nu\,\dd\mu^*+\gamma I(\mu^*)-c
=0.
\label{eq:proof-euler-lagrange-integral}
\end{equation}
by Tonelli's theorem and the integrand is nonnegative for any $x\in\R^d$, the equality of  \cref{eq:proof-euler-lagrange} must hold $\mu^*$-almost everywhere. Therefore, we have the upper bound
\begin{equation}
q_{\mu^*}(x)=\gamma^{-1}[c-V_\nu(x)]\le\gamma^{-1}[c-b+2\gamma m_1(\nu)]<+\infty
\end{equation}
for $\mu^*$-almost every $x$.The moment bound in \cref{lem:ed-kernel-energy-control} gives $m_1(\mu^*)<\infty$. 
Since $\Phi=V_\nu+\gamma q_\nu$ and $0\leq q_\nu\leq 2m_1(\nu)$ by \cref{eq:proof-nu-potential-bounds}, we also have
\begin{equation}
\int |\Phi|\,\dd\mu^*
\leq \int |V_\nu|\,\dd\mu^* + 2\gamma m_1(\nu)
<\infty.
\end{equation}
Thus $\mu^*\in\Pcal_{1,\Phi}(\R^d)$. 
Since $\overline{\mathcal F}_\nu$ agrees with $\mathcal F_\nu$ on this class, $\mu^*$ minimizes the original objective.

Fix $\mu\in\Pcal_{1,\Phi}(\R^d)$. 
Expanding the squared RKHS norm in \cref{eq:proof-energy-isometry} and using $q_\eta(x)=\langle h_\eta,\varphi(x)\rangle_{\mathcal H_E}$ for $\eta\in\Pcal_1(\R^d)$ gives
\begin{equation}
\begin{aligned}
\mathcal F_\nu(\mu)-\mathcal F_\nu(\mu^*)
&=\int (V_\nu+\gamma q_{\mu^*})\,\dd(\mu-\mu^*)
  +\frac{\gamma}{2}\ED_\rho^2(\mu,\mu^*)\\
&=\int (V_\nu+\gamma q_{\mu^*}-c)\,\dd\mu
  +\frac{\gamma}{2}\ED_\rho^2(\mu,\mu^*)\\
&\geq \frac{\gamma}{2}\ED_\rho^2(\mu,\mu^*).
\end{aligned}
\end{equation}
The second equality follows from \cref{eq:proof-euler-lagrange-integral}, and the inequality follows from \cref{eq:proof-euler-lagrange}.
This proves the quadratic growth bound \cref{eq:appendix-ed-quadratic-growth}.

If $\mu$ is also a minimizer, the objective gap is zero. Since $\gamma>0$, the bound implies $\ED_\rho(\mu,\mu^*)=0$, hence $\mu=\mu^*$ because $\ED_\rho$ is a metric on $\Pcal_1(\R^d)$.
Thus the minimizer is unique.
\end{proof}

We conclude this part by verifying that when we consider finite-sample approximation for $\mu$, the $\mathcal F_{\nu_N}(\mu)$ still admits a minimizer in $\Pcal_N^{\mathrm{eq}}(\R^d)$ as stated in \cref{lem:ed-finite-particle-attainment}.

\begin{proof}[Proof of \cref{lem:ed-finite-particle-attainment}]
This proof generally follows the idea of that of \cref{prop:ed-wellposedness} with $\nu=\nu_N\in\Pcal_1(\R^d)$.
Clearly, every measure in $\Pcal_N^{\mathrm{eq}}(\R^d)$ has finite support, and thus $\Pcal_N^{\mathrm{eq}}(\R^d)\subseteq\Pcal_{1,\Phi}(\R^d)$.
The proof of \cref{prop:ed-wellposedness} shows that $\mathcal F_{\nu_N}$ is bounded below. 
Since $\delta_0\in\Pcal_N^{\mathrm{eq}}(\R^d)$ has finite objective value, the infimum $f_N^*$ is finite.

Let $\{\mu_n\}_{n=1}^\infty\subseteq\Pcal_N^{\mathrm{eq}}(\R^d)$ be a minimizing sequence with $\mathcal F_{\nu_N}(\mu_n)\to f_N^*$ as $n\to\infty$.
The estimates \cref{eq:proof-sublevel-energy-bound,eq:proof-uniform-tightness} show that $\{\mu_n\}_{n=1}^\infty$ is uniformly tight, and consequently, the Bolzano--Weierstrass theorem implies that the sequence of the supported particles $\{(z_1^{(n)},\cdots,z_N^{(n)})\}_{n=1}^\infty$ of $\{\mu_n\}_{n=1}^\infty$ admits a subsequence of particle vectors $(z_1^{(n_k)},\ldots,z_N^{(n_k)})$ converging to some $z^*=(z_1^*,\ldots,z_N^*)\in(\R^d)^N$.
By setting $\mu^*=N^{-1}\sum_{i=1}^N\delta_{z_i^*}\in\Pcal_N^{\mathrm{eq}}(\R^d)$, a similar deduction following \cref{eq:proof-direct-method-minimizer} shows that $\mu^*$ is also the minimizer in $\Pcal_N^{\mathrm{eq}}(\R^d)$.
\end{proof}

\subsection{Reference sensitivity}
\label{app:ed-reference-stability}
We now prove \cref{prop:ed-main-reference-stability} using the quadratic-growth bound \cref{eq:appendix-ed-quadratic-growth}.

\begin{proof}[Proof of \cref{prop:ed-main-reference-stability}]
Fix $\nu\in\Pcal_1(\R^d)$.
Define the probability law
\begin{equation}
\beta_\nu(\dd x)=Z_\nu^{-1}L_y(x)\nu(\dd x).
\label{eq:proof-bayes-law}
\end{equation}
where $Z_\nu=\int L_y\dd\nu$ is the normalizer satisfying $0<Z_\nu<\infty$ in that $L_y$ is strictly positive and bounded above by $M_y<\infty$.
It follows that $\beta_\nu\in\Pcal_1(\R^d)$ as $m_1(\beta_\nu)\leq (M_y/Z_\nu)m_1(\nu)<\infty$.
Moreover, because $r\mapsto r|\log r|$ is bounded on $(0,M_y]$,
\begin{equation}
\int|\Phi_y|\dd\beta_\nu
=Z_\nu^{-1}\int L_y|\log L_y|\,\dd\nu
<\infty,
\label{eq:proof-bayes-integrability}
\end{equation}
so $\beta_\nu\in\Pcal_{1,\Phi_y}(\R^d)$.

For every $\mu\in\Pcal_{1,\Phi_y}(\R^d)$, the Bayesian analysis objective is well-defined and writes
\begin{equation}
\int\Phi_y\dd\mu+\KL(\mu~\|~\nu)
=\KL(\mu~\|~\beta_\nu)-\log Z_\nu,
\label{eq:proof-kl-identity}
\end{equation}
which admits a unique minimizer $\mu=\beta_\nu$.
\Cref{prop:ed-wellposedness} likewise yields the unique ED analysis target $\mathcal A_{y,\gamma}(\nu)$ as well.

Next, we establish \cref{eq:ed-main-reference-stability}.
For $\nu_1,\nu_2\in\Pcal_1(\R^d)$, write $\mu_k=\mathcal A_{y,\gamma}(\nu_k)$, $u_k=h_{\mu_k}$, and $a_k=h_{\nu_k}$ for $k=1,2$.
Applying \cref{eq:appendix-ed-quadratic-growth} once to each reference gives
\begin{equation}
\begin{aligned}
\mathcal F_{\nu_1}(\mu_2)-\mathcal F_{\nu_1}(\mu_1)
&\geq\frac{\gamma}{2}
\operatorname{ED}_{\rho}^2(\mu_2,\mu_1),\\
\mathcal F_{\nu_2}(\mu_1)-\mathcal F_{\nu_2}(\mu_2)
&\geq\frac{\gamma}{2}
\operatorname{ED}_{\rho}^2(\mu_1,\mu_2).
\end{aligned}
\label{eq:proof-two-sided-growth}
\end{equation}
Adding the two inequalities cancels the observation-loss terms, resulting in
\begin{equation}
\operatorname{ED}_{\rho}^2(\nu_1,\mu_2)-\operatorname{ED}_{\rho}^2(\nu_1,\mu_1)+\operatorname{ED}_{\rho}^2(\nu_2,\mu_1)-\operatorname{ED}_{\rho}^2(\nu_2,\mu_2)\ge2\operatorname{ED}_{\rho}^2(\mu_1,\mu_2)
\end{equation}
and expanding the squared norms via \cref{eq:proof-energy-isometry} yields
\begin{equation}
\lVert h_{\mu_1}-h_{\mu_2}\rVert_{\mathcal H_E}^2
\leq\langle h_{\nu_1}-h_{\nu_2},h_{\mu_1}-h_{\mu_2}\rangle_{\mathcal H_E}
\leq\lVert h_{\nu_1}-h_{\nu_2}\rVert_{\mathcal H_E}\lVert h_{\mu_1}-h_{\mu_2}\rVert_{\mathcal H_E}
\label{eq:proof-nonexpansive-cs}
\end{equation}
by recalling the kernel representation \cref{eq:proof-energy-isometry}.
which gives $\lVert h_{\mu_1}-h_{\mu_2}\rVert_{\mathcal H_E}\leq\lVert h_{\nu_1}-h_{\nu_2}\rVert_{\mathcal H_E}$, or equivalently, \cref{eq:ed-main-reference-stability}.

Finally, we prove \cref{eq:bayes-reference-sensitivity}.
Suppose first that $L_y$ is nonconstant.
Choose distinct points $x_-,x_+\in\R^d$ with $L_y(x_+)>L_y(x_-)$, and set $\ell_-=L_y(x_-)$ and $\ell_+=L_y(x_+)$.
For $\varepsilon\in(0,1)$, define
\begin{equation}
\nu_0=\delta_{x_-},
\qquad
\nu_\varepsilon=(1-\varepsilon)\delta_{x_-}+\varepsilon\delta_{x_+}.
\label{eq:proof-two-point-priors}
\end{equation}
By \cref{eq:proof-bayes-law}, we have $\mathcal B_y(\nu_0)=\delta_{x_-}$ and
\begin{equation}
\mathcal B_y(\nu_\varepsilon)=(1-q_\varepsilon)\delta_{x_-}+q_\varepsilon\delta_{x_+},
\qquad
q_\varepsilon=\frac{\varepsilon\ell_+}{(1-\varepsilon)\ell_-+\varepsilon\ell_+}.
\label{eq:proof-two-point-posteriors}
\end{equation}
For any distinct points $x_1,x_2\in\R^d$ and $s,t\in[0,1]$, evaluating \cref{eq:negative-distance-kernel} at $\eta=(s-t)(\delta_{x_2}-\delta_{x_1})$ gives
\begin{equation}
\operatorname{ED}_{\rho}^2\bigl((1-s)\delta_{x_1}+s\delta_{x_2},(1-t)\delta_{x_1}+t\delta_{x_2}\bigr)
=2\rho(x_1,x_2)(s-t)^2.
\label{eq:proof-two-point-ed}
\end{equation}
Applying \cref{eq:proof-two-point-ed} to \cref{eq:proof-two-point-priors,eq:proof-two-point-posteriors} yields
\begin{equation}
\frac{\operatorname{ED}_{\rho}\bigl(\mathcal B_y(\nu_\varepsilon),\mathcal B_y(\nu_0)\bigr)}{\operatorname{ED}_{\rho}(\nu_\varepsilon,\nu_0)}
=\frac{q_\varepsilon}{\varepsilon}
=\frac{\ell_+}{(1-\varepsilon)\ell_-+\varepsilon\ell_+}
\to\frac{\ell_+}{\ell_-}
\label{eq:proof-bayes-ratio-limit}
\end{equation}
as $\varepsilon\to 0^+$.
Taking the supremum over all pairs $(x_-,x_+)$ with $L_y(x_+)>L_y(x_-)$ gives the lower bound $\kappa_y$, including $+\infty$ when $m_y=0$.
If instead $L_y$ is constant, then $\mathcal B_y$ is the identity on $\Pcal_1(\R^d)$ and the supremum equals $1=\kappa_y$.
This proves \cref{eq:bayes-reference-sensitivity}.
\end{proof}

\subsection{Finite-sample bounds}
Finally, we provide finite-sample bounds for both Bayesian and ED analysis target.
\begin{proof}[Proof of \cref{cor:ed-finite-sample-bounds}]
For the ED target, let $X,X'\sim\nu$ be independent. By the independence of $X_1,\ldots,X_N$, the Hilbert-valued random variables $\varphi(X_i)-h_\nu$ are independent with mean zero and finite second moment
\begin{equation}
\E\bigl[\lVert\varphi(X)-h_\nu\rVert_{\mathcal H_E}^2\bigr]
=\E\bigl[\lVert\varphi(X)\rVert_{\mathcal H_E}^2\bigr]-\lVert h_\nu\rVert_{\mathcal H_E}^2
\leq 2m_1(\nu)
<\infty.
\label{eq:proof-ed-second-moment}
\end{equation}
Combining \cref{eq:ed-main-reference-stability,eq:proof-energy-isometry} therefore gives
\begin{equation}
\begin{aligned}
\E\Bigl[\operatorname{ED}_{\rho}^2\bigl(\mathcal A_{y,\gamma}(\nu_N),\mathcal A_{y,\gamma}(\nu)\bigr)\Bigr]
&\leq\E\bigl[\operatorname{ED}_{\rho}^2(\nu_N,\nu)\bigr]=\E\left[\left\lVert\frac{1}{N}\sum_{i=1}^N\bigl(\varphi(X_i)-h_\nu\bigr)\right\rVert_{\mathcal H_E}^2\right]\\
&=\frac{1}{N}\E\bigl[\lVert\varphi(X)-h_\nu\rVert_{\mathcal H_E}^2\bigr]=\frac{1}{2N}\E\bigl[\lVert\varphi(X)-\varphi(X')\rVert_{\mathcal H_E}^2\bigr]\\
&=\frac{\E[\lVert X-X'\rVert]}{N},
\end{aligned}
\label{eq:proof-ed-sampling-bound}
\end{equation}
where the final expectation is finite because $\nu\in\Pcal_1(\R^d)$.
This proves \cref{eq:ed-finite-sample-bound}.

For the Bayesian target, assume additionally that $m_y>0$.
By \cref{eq:proof-bayes-law}, we have $h_{\mathcal B_y(\nu)}=Z_\nu^{-1}\E_\nu[L_y(X)\varphi(X)]$ with $Z_\nu=\E_\nu[L_y(X)]$, which gives the zero-mean identity
\begin{equation}
\E_\nu\Bigl[L_y(X)\bigl(\varphi(X)-h_{\mathcal B_y(\nu)}\bigr)\Bigr]=0,
\label{eq:proof-bayes-zero-mean}
\end{equation}
together with the representation
\begin{equation}
h_{\mathcal B_y(\nu_N)}-h_{\mathcal B_y(\nu)}
=\frac{N^{-1}\sum_{i=1}^N L_y(X_i)\bigl(\varphi(X_i)-h_{\mathcal B_y(\nu)}\bigr)}{N^{-1}\sum_{i=1}^N L_y(X_i)}.
\label{eq:proof-bayes-error-fraction}
\end{equation}
Since $L_y(X_i)\geq m_y>0$ for every $i=1,\ldots,N$, the denominator in \cref{eq:proof-bayes-error-fraction} is at least $m_y$.
Using the independence of $X_1,\ldots,X_N$, the zero-mean identity \cref{eq:proof-bayes-zero-mean}, and the bound $L_y(X)\leq M_y=\kappa_y m_y$, we obtain
\begin{equation}
\begin{aligned}
\E\Bigl[\operatorname{ED}_{\rho}^2\bigl(\mathcal B_y(\nu_N),\mathcal B_y(\nu)\bigr)\Bigr]
&=\E\Bigl[\bigl\lVert h_{\mathcal B_y(\nu_N)}-h_{\mathcal B_y(\nu)}\bigr\rVert_{\mathcal H_E}^2\Bigr]\\
&\leq\frac{1}{Nm_y^2}\E_\nu\Bigl[L_y(X)^2\bigl\lVert\varphi(X)-h_{\mathcal B_y(\nu)}\bigr\rVert_{\mathcal H_E}^2\Bigr]\\
&\leq\frac{\kappa_y^2}{N}\E_\nu\Bigl[\bigl\lVert\varphi(X)-h_{\mathcal B_y(\nu)}\bigr\rVert_{\mathcal H_E}^2\Bigr].
\end{aligned}
\label{eq:proof-bayes-variance-step}
\end{equation}
For $U\sim\mathcal B_y(\nu)$ independent of $X$, we have $h_{\mathcal B_y(\nu)}=\E[\varphi(U)]$, so Jensen's inequality and \cref{eq:proof-energy-isometry} give
\begin{equation}
\bigl\lVert\varphi(x)-h_{\mathcal B_y(\nu)}\bigr\rVert_{\mathcal H_E}^2
\leq\E\bigl[\lVert\varphi(x)-\varphi(U)\rVert_{\mathcal H_E}^2\bigr]
=2\E[\lVert x-U\rVert]
\label{eq:proof-bayes-jensen}
\end{equation}
for every $x\in\R^d$.
Taking expectations over $X\sim\nu$ and substituting into \cref{eq:proof-bayes-variance-step} yields \cref{eq:bayes-finite-sample-bound}.
\end{proof}

\section{Distribution-level interpretation of EDFlow}
\label{app:ed-transport-interpretation}
Fix the assimilation time $t$ and let $s$ denote artificial analysis time.
Consider a curve of probability measures $(\mu_{t,s})_{s\ge 0} \subset \mathcal{P}_2(\R^d) \subset \mathcal{P}_1(\R^d)$ with $\int |\Phi_t|\,\dd\mu_{t,s} < \infty$, so that $\mu_{t,s} \in \mathcal{P}_{1,\Phi_t}(\R^d)$.
Assume formally that the chain rule and integration by parts apply with vanishing boundary terms. 
When $\mu$ and $\pi_t^{\mathrm f}$ admit densities, the first variation of \cref{eq:ed-analysis-objective}, up to an additive constant, yields the descent field
\begin{equation}
\begin{aligned}
\psi_{t,\mu}(z) &= \frac{\delta \mathcal F_t}{\delta \mu}(z)
= \Phi_t(z) + \gamma_t \left[\int \rho(z,x)\,\pi_t^{\mathrm f}(\dd x) - \int \rho(z,z')\,\mu(\dd z')\right], \\
g_{t,\mu}(z) &= -\nabla_z \psi_{t,\mu}(z).
\end{aligned}
\label{eq:ed-first-variation}
\end{equation}
Because $\lVert \nabla_z \rho(z,x)\rVert = 1$ for $x \neq z$, the two interaction terms in $g_{t,\mu}$ are uniformly bounded, so $g_{t,\mu} \in L^2(\mu;\R^d)$ whenever $\nabla \Phi_t \in L^2(\mu;\R^d)$, see \citet{arbel2019mmdflow} and \citet{wild2023deepensembles} for related discrepancy flows.
Let $\mathcal{T}_{\mu,t}$ be a bounded linear operator on $L^2(\mu;\R^d)$ with inner product $\langle a,b\rangle_\mu = \int a(x)^\top b(x)\,\mu(\dd x)$. For square-integrable descent fields, the induced continuum transport satisfies
\begin{equation}
\partial_s \mu_{t,s} + \nabla \cdot (\mu_{t,s} v_{t,s}) = 0, \qquad \mu_{t,0} = \pi_t^f, \qquad v_{t,s} = \mathcal{T}_{\mu_{t,s},t} g_{t,\mu_{t,s}}.
\end{equation}
Writing $\mu = \mu_{t,s}$ and $g = g_{t,\mu}$, formal differentiation gives
\begin{equation}
\frac{\dd}{\dd s}\mathcal{F}_t(\mu_{t,s}) = -\langle g, v_{t,s}\rangle_\mu = -\langle g, \mathcal{T}_{\mu,t} g\rangle_\mu.
\label{eq:ed-transport-dissipation}
\end{equation}
When $\mathcal{T}_{\mu,t}$ is self-adjoint and positive semidefinite on $L^2(\mu;\R^d)$, the objective $\mathcal{F}_t(\mu_{t,s})$ is nonincreasing.
If $\mathcal T_{\mu,t}$ is strictly positive definite, then $\langle g,\mathcal T_{\mu,t}g\rangle_\mu=0$ holds exactly when $g=0$.
Since $v_{t,s}=\mathcal T_{\mu,t}g$, we obtain
\begin{equation}
v_{t,s} = 0 \iff g_{t,\mu} = 0 \quad \text{in } L^2(\mu;\R^d).
\end{equation}
In particular, $\mathcal{T}_{\mu,t} = I$ gives the gradient flow for the 2-Wasserstein distance $W_2$, $\mathcal{T}_{\mu,t} = M_t\succ 0$ induces a covariance-weighted Wasserstein geometry, and a bounded symmetric positive-definite matrix-valued kernel $K_t$ defines a self-adjoint integral operator $$(\mathcal{K}_{\mu,t}a)(x) = \int K_t(x,z)a(z)\,\mu(\dd z)$$ corresponding to a kernelized Stein-type geometry.

For EDFlow-MK, $\mathcal{T}_{\mu,t}^{\mathrm{MK}} = M_t \mathcal{K}_{\mu,t}$. When $K_t = k_t I$ is a scalar positive-semidefinite kernel, $M_t$ and $\mathcal{K}_{\mu,t}$ commute and $\mathcal{T}_{\mu,t}^{\mathrm{MK}}$ reduces to the self-adjoint positive-semidefinite operator with kernel $k_t(x,z)M_t$ (cf. \citet{hu2021pff}).
For a coordinatewise diagonal kernel with distinct bandwidths, a non-diagonal $M_t$ need not commute with $\mathcal K_{\mu,t}$. 
If the operators do not commute, $M_t\mathcal K_{\mu,t}$ is not self-adjoint. 
A symmetric positive-semidefinite alternative is $M_t^{1/2}\mathcal K_{\mu,t}M_t^{1/2}$.
Nevertheless, whenever $M_t$ is invertible and $\mathcal{K}_{\mu,t}$ is injective, $M_t\mathcal{K}_{\mu,t}$ avoids computing matrix square roots at each cycle while preserving the exact same equilibrium set $v_{t,s} = 0 \iff g_{t,\mu} = 0$.

Finally, taking $\widehat\pi_{t,N}^{\mathrm f}$ as both reference and initial law, evaluating the smoothed flow with $\rho_\epsilon$ at $\mu = N^{-1}\sum_{i=1}^N \delta_{z_i}$ where $\nabla_z\rho_\epsilon(z,z) = 0$, and rescaling analysis time by $\tau = \gamma_t s$ recovers \cref{eq:ed-particle-flow} and its transport variants while preserving the sign of the energy derivative in \cref{eq:ed-transport-dissipation} for the corresponding smoothed objective.
\section{Experimental Details}
\label{app:experimental-details}

We tuned the filter hyperparameters on short runs using three development seeds, then evaluated the frozen settings on longer runs using 20 evaluation seeds. 
All tuning and evaluation runs for the double-well, Lorenz--96, and Kuramoto--Sivashinsky experiments used PyTorch on a Tesla V100 GPU in single precision.
\subsection{Baseline filter updates}
\label{app:baseline-particle-updates}

Let $\{x_t^{\mathrm f,i}\}_{i=1}^N$ be the forecast ensemble,
$\mathcal H_t$ the observation map, and $R$ the observation-error covariance.
The likelihood is denoted by $p(y_t\mid x)$.

\paragraph{Particle filters.}
The bootstrap particle filter (BPF) \citep{gordon1993bootstrap} and a Gaussian post-regularized particle filter (RPF) \citep{musso2001regularised} use the same normalized likelihood weights and systematic resampling. 
The weights are
\begin{equation}
 w_t^i=\frac{p(y_t\mid x_t^{\mathrm f,i})}
 {\sum_{j=1}^N p(y_t\mid x_t^{\mathrm f,j})}.
 \label{eq:appendix-pf-update}
\end{equation}
We draw ancestor indices $a_i$ by systematic resampling with weights $\{w_t^i\}_{i=1}^N$.
The RPF adds an independent Gaussian perturbation to each resampled particle,
\begin{equation}
 x_t^{\mathrm a,i}=x_t^{\mathrm f,a_i}
 +r\left(\frac{4}{3N}\right)^{1/5}
 \sqrt{V_t}\,\xi_t^i,\qquad
 \xi_t^i\overset{\mathrm{iid}}{\sim}\mathcal N(0,1),
\end{equation}
where $V_t$ is the likelihood-weighted variance of the forecast particles before resampling. 
The factor $(4/(3N))^{1/5}$ comes from the normal-reference bandwidth rule for a Gaussian kernel in one dimension, and $r$ scales the resulting bandwidth.

\paragraph{Ensemble Kalman filter.}
We inflate the forecast anomalies by $\lambda_{\mathrm{EnKF}}$ to obtain
\begin{equation}
 \widetilde x_t^{\mathrm f,i}
 =\bar x_t^{\mathrm f}
 +\lambda_{\mathrm{EnKF}}\bigl(x_t^{\mathrm f,i}-\bar x_t^{\mathrm f}\bigr).
\end{equation}
Let $C_{xy,t}$ be the sample cross-covariance between the inflated forecast particles and their predicted observations $\mathcal H_t(\widetilde x_t^{\mathrm f,i})$, and let $C_{yy,t}$ be the sample covariance of these predicted observations.
The stochastic EnKF \citep{houtekamer1998enkf} uses
\begin{equation}
 \begin{aligned}
 K_t&=C_{xy,t}(C_{yy,t}+R)^{-1},\\
 x_t^{\mathrm a,i}&=\widetilde x_t^{\mathrm f,i}
 +K_t\!\left[y_t+\eta_t^{(i)}-\mathcal H_t(\widetilde x_t^{\mathrm f,i})\right],\\
 \eta_t^{(i)}&\overset{\rm iid}{\sim}\mathcal N(0,R).
 \end{aligned}
 \label{eq:appendix-enkf-update}
\end{equation}

\paragraph{Local ensemble transform Kalman filter.}
At coordinate $m$, let $Y'_m$ be the $N$-by-local-observation matrix of forecast observation anomalies, $d_m$ the local innovation, and $W_m$ the local observation precision. 
For an observation $j$ at periodic distance $\delta_{mj}$ from coordinate $m$, the diagonal entry of $W_m$ is
\begin{equation}
(W_m)_{jj}
=\frac{1}{\sigma^2}
 \exp\!\left[-\frac{\delta_{mj}^2}{2r^2}\right]
 \mathbf{1}\{\delta_{mj}\leq\ell\},
\end{equation}
where $\sigma^2$ is the observation error variance, $r$ is the Gaussian decay scale, and $\ell$ is the cutoff distance.
With covariance inflation $\lambda$, LETKF \citep{hunt2007letkf} computes

\begin{equation}
 \begin{aligned}
 P_m&=\frac{N-1}{\lambda}I_N+Y'_mW_m(Y'_m)^\top,\\
 \bar w_m&=P_m^{-1}Y'_mW_md_m,\qquad
 T_m=\bigl[(N-1)P_m^{-1}\bigr]^{1/2},
 \end{aligned}
 \label{eq:appendix-letkf-weights}
\end{equation}
using the symmetric square root. 
The analysis members are
\begin{equation}
 x_{t,m}^{\mathrm a,i}=\bar x_{t,m}^{\mathrm f}
 +\sum_{j=1}^{N}\bigl[(T_m)_{ij}+(\bar w_m)_j\bigr]
 (x_{t,m}^{\mathrm f,j}-\bar x_{t,m}^{\mathrm f}).
 \label{eq:appendix-letkf-update}
\end{equation}

\paragraph{Stein variational gradient descent.}
Let $s_t^{\mathrm f}(z)$ denote the forecast-prior score and define
\begin{equation}
 q_t(z)=s_t^{\mathrm f}(z)+\nabla_z\log p(y_t\mid z).
\end{equation}
With an interaction kernel $k$, SVGD \citep{liu2016svgd} takes the update
\begin{equation}
 z_i^{k+1}=z_i^k+\frac{\eta}{N}\sum_{j=1}^N
 \left[k(z_j^k,z_i^k)q_t(z_j^k)
 +\nabla_{z_j}k(z_j^k,z_i^k)\right].
 \label{eq:appendix-svgd-update}
\end{equation}

\paragraph{Ensemble score filter.}
EnSF evolves Gaussian particles from diffusion time $s=1$ to $s=0$.
Following \citet{bao2024ensf}, we use a single forecast member to approximate the forecast score. 
We pair particle $i$ with forecast member $i$, giving
\begin{equation}
 \widehat s_{i,s}^{\mathrm f}(z_i)
 =\frac{\alpha(s)x_t^{\mathrm f,i}-z_i}{\beta^2(s)},\qquad
 \alpha(s)=1-(1-\epsilon_a)s,\quad
 \beta^2(s)=\epsilon_b+(1-\epsilon_b)s.
 \label{eq:appendix-ensf-forecast-score}
\end{equation}
For the reverse step from $s_{j+1}$ to $s_j$, let $z=z_i(s_{j+1})$ and evaluate the coefficients at $s_*$. 
The update is
\begin{equation}
\begin{aligned}
 z_i(s_j)
 &= z+\Delta s\left\{
 g^2(s_*)\left[\widehat s_{i,s_*}^{\mathrm f}(z)
 +(1-s_*)\nabla_z\log p(y_t\mid z)\right]-f(s_*)z
 \right\}\\
 &\quad +g(s_*)\sqrt{\Delta s}\,\xi_{i,j},
 \qquad \xi_{i,j}\overset{\mathrm{iid}}{\sim}\mathcal N(0,I).
\end{aligned}
\label{eq:appendix-ensf-update}
\end{equation}
where $f(s)=-(1-\epsilon_a)/\alpha(s)$ and $g^2(s)=(1-\epsilon_b)-2\beta^2(s)f(s)$.

\subsection{Double-well configurations}
\label{app:double-well-baseline-details}

For the model in \cref{subsec:experiment-doublewell}, the truth starts at $-1$ and the initial ensemble perturbation has standard deviation $0.3$ at each ensemble size.
\paragraph{Filter settings.}
SVGD estimates the forecast density by placing a Gaussian kernel with standard deviation $h$ at each forecast particle and averaging the kernels.
\begin{equation}
\widehat p_t^{\rm f}(x)=\frac1N\sum_{j=1}^N
 \mathcal N(x;x_t^{\mathrm{f},j},h^2).
\label{eq:dw-svgd-kde}
\end{equation}
The resulting forecast score is
\begin{equation}
\begin{aligned}
s_t^{\rm f}(x)&=\frac{\sum_jw_j(x)x_t^{\mathrm{f},j}-x}{h^2},\\
w_j(x)&=\frac{\exp[-(x-x_t^{\mathrm{f},j})^2/(2h^2)]}
{\sum_l\exp[-(x-x_t^{\rm f,l})^2/(2h^2)]}.
\end{aligned}
\label{eq:dw-svgd-kde-score}
\end{equation}
Separately, the scalar interaction kernel is
\begin{equation}
k(z,z')=\exp\!\left[-\frac{(z-z')^2}{2b}\right].
\label{eq:dw-svgd-rbf}
\end{equation}
SVGD evaluates the interaction kernel at the current analysis particles.
It uses the Euler update without a preconditioner and holds the selected bandwidths fixed throughout evaluation.

\Cref{tab:dw-frozen-settings} lists the frozen settings for each observation model and ensemble size.

\begin{table}
\centering
\small
\setlength{\tabcolsep}{4pt}
\caption{Frozen filter settings for the double-well evaluation.
Each observation column lists settings in the order $N=5,20,1000$.}
\label{tab:dw-frozen-settings}
\begin{tabularx}{\linewidth}{@{}lYYlc@{}}
\toprule
Method and parameters & Linear obs. & Nonlinear obs. & Update scheme & Steps \\
\midrule
EDFlow, $\gamma$
    & $10,\ 10,\ 10$
    & $10,\ 20,\ 20$
    & Euler ($\Delta\tau=0.01$)
    & 100 \\
\addlinespace[2pt]
EnKF, $\lambda_{\mathrm{EnKF}}$
    & $2.25,\ 1.75,\ 1.5$
    & $2,\ 1.75,\ 1.75$
    & Perturbed EnKF
    & -- \\
\addlinespace[2pt]
RPF, $r$
    & $3,\ 3,\ 3$
    & $0.5,\ 2,\ 3$
    & Resampling + jitter
    & -- \\
\addlinespace[2pt]
EnSF, $(\epsilon_a,\epsilon_b)$
    & $(0.98,0.1)$ for all $N$
    & $(0.1,0.01)$\newline $(0.98,0.1)$\newline $(0.3,0.01)$
    & Euler--Maruyama
    & 100 \\
\addlinespace[2pt]
SVGD, $(\eta,b,h)$
    & $(0.006,0.025,0.2)$\newline $(0.006,0.8,0.2)$\newline $(0.006,0.4,0.2)$
    & $(0.00025,0.8,0.2)$\newline $(0.00025,0.2,0.2)$\newline $(0.006,0.8,0.1)$
    & Euler
    & 100 \\
\bottomrule
\end{tabularx}
\end{table}
\subsection{Lorenz--96 configurations}
\label{app:l96-shock-tuning}

We integrate \cref{eq:l96-shock-dynamics} using RK4 with step size $0.01$ and ten model steps per analysis.
Evaluation follows 1000 spinup steps. The initial ensemble perturbation has standard deviation $1$.

At cycles 101, 161, 221, 281, and 341, the truth receives a shock
with amplitude $a_{\mathrm{shock}}$ equal to $0.1$, $0.2$, $0.3$,
$0.4$, and $0.5$, respectively. The update is
\begin{equation}
x^\dagger \leftarrow x^\dagger
+a_{\mathrm{shock}}\,|x^\dagger|\odot z,
\qquad z\sim\mathcal N(0,I_{40}),
\end{equation}
where the absolute value and multiplication are applied componentwise.

\paragraph{Filter settings.}
With $N=20$ particles in $d=40$ dimensions, the sample forecast covariance has rank at most 19 and its spatial correlations are susceptible to sampling noise. 
LETKF applies truncated Gaussian weights to the observation precision in each local analysis, with decay scale $r$ and cutoff distance $\ell$.
SVGD--Gaussian uses the Gaspari--Cohn correlation function $g_{\mathrm{GC}}$ on the periodic grid~\citep{gaspari1999correlation}.
For localization radius $r$, the taper, covariance with a fixed diagonal ridge, and Gaussian prior score are
\begin{equation}
\begin{aligned}
(T_{\mathrm{GC}}^{(r)})_{ij}
  &= g_{\mathrm{GC}}\!\left(\frac{\delta_c(i,j)}{r}\right),\\
C_{t,r} &= \widehat P_t\odot T_{\mathrm{GC}}^{(r)} + 10^{-12}I_d,\\
s_t^{\mathrm f}(z) &= -C_{t,r}^{-1}(z-\bar x_t^{\mathrm f}).
\end{aligned}
\end{equation}
SVGD--KDE uses a Gaussian-mixture prior centered at the forecast ensemble,
\begin{equation}
\begin{aligned}
\widehat p_t^{\mathrm f}(z)&=\frac1N\sum_{j=1}^{N}
\mathcal N(z;x_t^{\mathrm f,j},h_t^2I_d),
\quad s_t^{\mathrm f}(z)=\nabla_z\log\widehat p_t^{\mathrm f}(z),\quad
h_t=\max\!\left\{0.05,\frac{c\,m_t}{\sqrt d}\right\}.
\end{aligned}
\label{eq:l96-svgd-kde}
\end{equation}
Here $c$ is the bandwidth multiplier and $m_t$ is the median of the positive pairwise Euclidean distances among the forecast particles.

Both variants use the scalar Euclidean RBF interaction
\begin{equation}
k(z,z')=\exp\!\left[-\frac{\|z-z'\|^2}{2db}\right].
\end{equation}
LETKF's localization scale $r$ and observation-neighborhood half-width $\ell$, and SVGD--Gaussian's covariance radius $r$, use periodic state-index distance.

\begin{figure}
\centering
\includegraphics[width=0.88\textwidth]{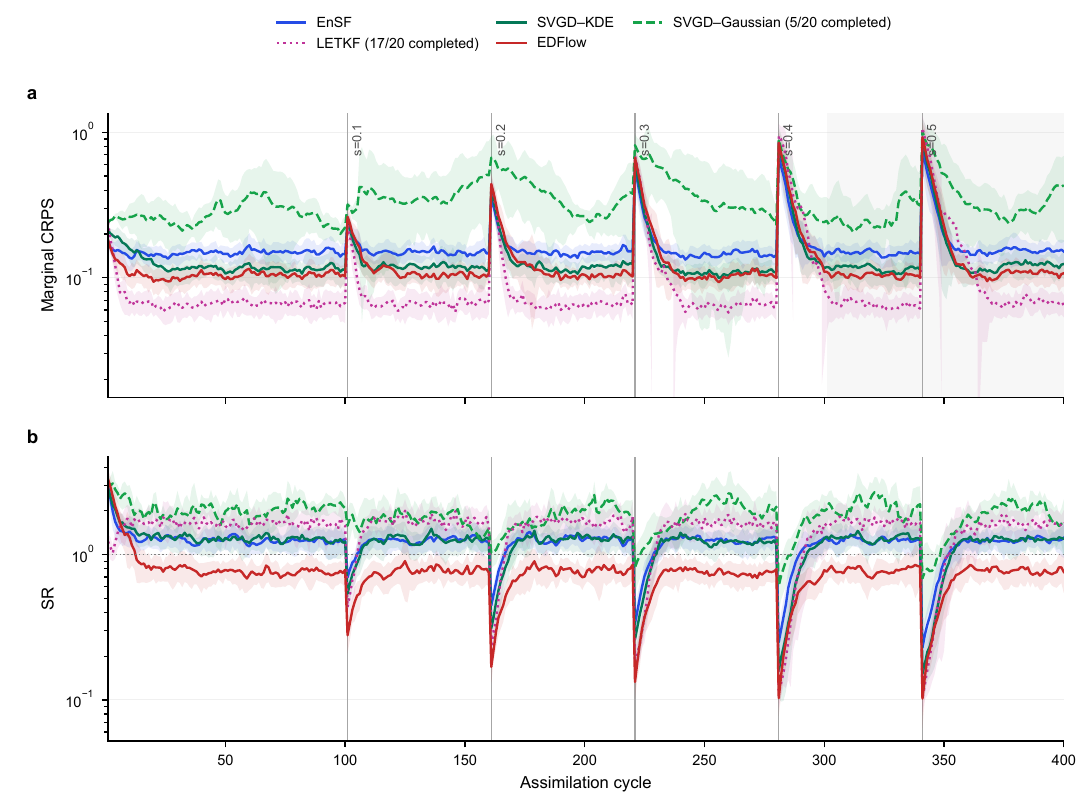}
\caption{Lorenz--96 coordinate-averaged CRPS (a) and cyclewise SR (b).
Lines show means and bands show $\pm 1$ SD across completed trajectories.
Vertical lines mark shocks to the truth and are labeled with their amplitudes $a_{\mathrm{shock}}$, as in \cref{fig:l96-shock-recovery}.}
\label{fig:l96-probabilistic}
\end{figure}

\Cref{tab:l96-frozen-settings} lists the frozen settings.
\Cref{fig:l96-probabilistic} shows how CRPS and SR evolve across the shock events.

\begin{table}
\centering
\small
\setlength{\tabcolsep}{4pt}
\caption{Frozen filter settings for the Lorenz--96 evaluation.}
\label{tab:l96-frozen-settings}
\begin{tabularx}{\linewidth}{@{}lYlc@{}}
\toprule
Method & Parameter values &Update scheme & Steps \\
\midrule
EDFlow & $\gamma=10$ & Euler ($\Delta\tau=0.01$) & 100 \\
\addlinespace[2pt]
EnSF & $(\epsilon_a,\epsilon_b)=(0.5,0.1)$ & Euler--Maruyama & 600 \\
\addlinespace[2pt]
LETKF & $(\lambda,r,\ell)=(2.4,4,19)$ & Direct update & -- \\
\addlinespace[2pt]
SVGD--Gaussian & $(\eta,b,r)=(0.001,0.4,2)$ & Euler & 100 \\
\addlinespace[2pt]
SVGD--KDE & $(\eta,b,c)=(0.006,0.4,1.0)$ & Euler & 100 \\
\bottomrule
\end{tabularx}
\end{table}

\subsection{KSE configurations}
\label{app:kse-tuning-configurations}

We integrate \cref{eq:kse-dynamics} using a dealiased pseudo-spectral solver with fourth-order exponential time-differencing Runge--Kutta integration (ETDRK4)~\citep{kassam2005etdrk4} with physical time step $\Delta s=0.05$ and 100 model steps per analysis. 
We spin up the truth for 2000 steps from low-mode random initial states. 
We apply independent Gaussian perturbations with standard deviation $0.25$ to the initial ensemble, remove each member's spatial mean, and advance the ensemble for 400 further steps.

\paragraph{Filter settings.}
The M and MK variants of EDFlow and SVGD use the localized forecast covariance $P_t(L_{\rm M})$ in \cref{eq:localized-covariance-preconditioner}, where $L_{\rm M}$ is the method-specific transport localization half-width.
For EDFlow-M and EDFlow-MK, the covariance ridge in the transport matrix is $\lambda_t=0$. 
The transport matrix is
\begin{equation}
M_t =
\begin{cases}
\displaystyle
\frac{P_t(L_{\rm M})}
{\max\{10^{-12},\,d^{-1}\operatorname{tr}(P_t(L_{\rm M}))\}},
& \text{for the M variants},\\[4pt]
P_t(L_{\rm M}), & \text{for the MK variants}.
\end{cases}
\end{equation}

Both SVGD variants use the Gaussian forecast prior $\mathcal{N}(\bar{x}_t^{\mathrm f},P_t(L_{\rm P}))$, where $L_{\rm P}$ is the prior localization half-width.
The forecast prior and transport matrix are fixed within each analysis cycle.
The posterior score is
\begin{equation}
q_t(z)
=
-P_t(L_{\rm P})^{-1}(z-\bar{x}_t^{\mathrm f})
+\nabla_z\log p(y_t\mid z).
\end{equation}
The covariance-preconditioned SVGD update~\citep{hu2021pff} is
\begin{equation}
z_i^{k+1}
=
z_i^k+\frac{\eta}{N}M_t\sum_{j=1}^{N}
\left[
K_{t,k}(z_j^k,z_i^k)q_t(z_j^k)
+\nabla_{z_j}\!\cdot K_{t,k}(z_j^k,z_i^k)
\right].
\label{eq:kse-svgd-preconditioned-update}
\end{equation}
SVGD-M uses the Euclidean RBF kernel
\begin{equation}
K_{t,k}(z,z')
=
\exp\!\left[-\frac{\|z-z'\|^2}{2b_k}\right]I_d,
\label{eq:kse-svgd-m-kernel}
\end{equation}
with $b_k$ set by the median rule.

SVGD-MK and EDFlow-MK use the same diagonal matrix-valued RBF kernel with bandwidth scale $a=0.2$. 
Each method evaluates the kernel using its own forecast covariance, with $u_{\min}=2^{-126}$ in single precision.
\begin{equation}
K_t^{\mathrm{MK}}(z,z')
=
\operatorname{diag}\!\left(
  \left[
    \exp\!\left(
      -\frac{(z_r-z'_r)^2}{2a\max\{(M_t)_{rr},u_{\min}\}}
    \right)
  \right]_{r=1}^{d}
\right),
\end{equation}
The shared kernel enters the SVGD update in
\cref{eq:kse-svgd-preconditioned-update} and the coordinatewise aggregation of the EDFlow particle fields before transport by $M_t$.

Following \citet{xiong2026ensflr}, EnSF-LR-localized applies EnSF to the observed coordinates $O=\{1,9,\ldots,1017\}$.
It transfers the increments to each unobserved coordinate $r$ using normalized triangular weights $a_{rj}$ and ridge-regularized slopes $b_{rj}$ given by
\begin{equation}
\begin{aligned}
t_{rj}&=T^{(L_{\rm LR})}_{rj},
& a_{rj}&=\frac{t_{rj}}{\sum_{k\in O}t_{rk}},\\
b_{rj}&=\operatorname{clip}_{[-2,2]}\!\left(
\frac{(\widehat P_t)_{rj}}{(\widehat P_t)_{jj}+\lambda_{\rm LR}}\right),
&&j\in O,
\end{aligned}
\label{eq:appendix-ensf-lr-regression}
\end{equation}
where $L_{\rm LR}$ is the regression half-width and $\lambda_{\rm LR}$ is its ridge.
The completed analysis is
\begin{equation}
\begin{aligned}
x_j^{\rm a,i}&=x_j^{\rm EnSF,i}, &&j\in O,\\
x_r^{\rm a,i}&=x_r^{\rm f,i}+\sum_{j\in O}a_{rj}b_{rj}
\bigl(x_j^{\rm EnSF,i}-x_j^{\rm f,i}\bigr), &&r\notin O.
\end{aligned}
\label{eq:appendix-ensf-lr-update}
\end{equation}

Both latent filters use the autoencoder introduced in \cref{subsec:kse-sparse-assimilation}, with separate periodic convolutional encoders for the forecast state and observations and a common decoder.
We train the autoencoder for 400 epochs on 8192 snapshots from 32 trajectories and select the checkpoint by validation loss on 2048 snapshots from eight separate trajectories. 
The weights are fixed during assimilation.

Let $m_z$ and $s_z$ denote the vectors of coordinatewise means and standard deviations of the raw validation-state codes, and let $S=\operatorname{diag}(s_z)$.
Both latent filters use these statistics to standardize the state and observation codes.
The Gaussian observation loss is centered at the standardized observation code $\tilde o_t=S^{-1}(o_t-m_z)$.
The validation estimate of the observation-noise standard deviation in raw latent units is $\sigma_z$.
After standardization, coordinate $j$ has noise standard deviation $\sigma_z/(s_z)_j$, giving $R_z=\sigma_z^2 S^{-2}$ in \cref{eq:latent-edflow-gaussian-loss}.

\begin{figure}
\centering
\includegraphics[width=0.88\textwidth]{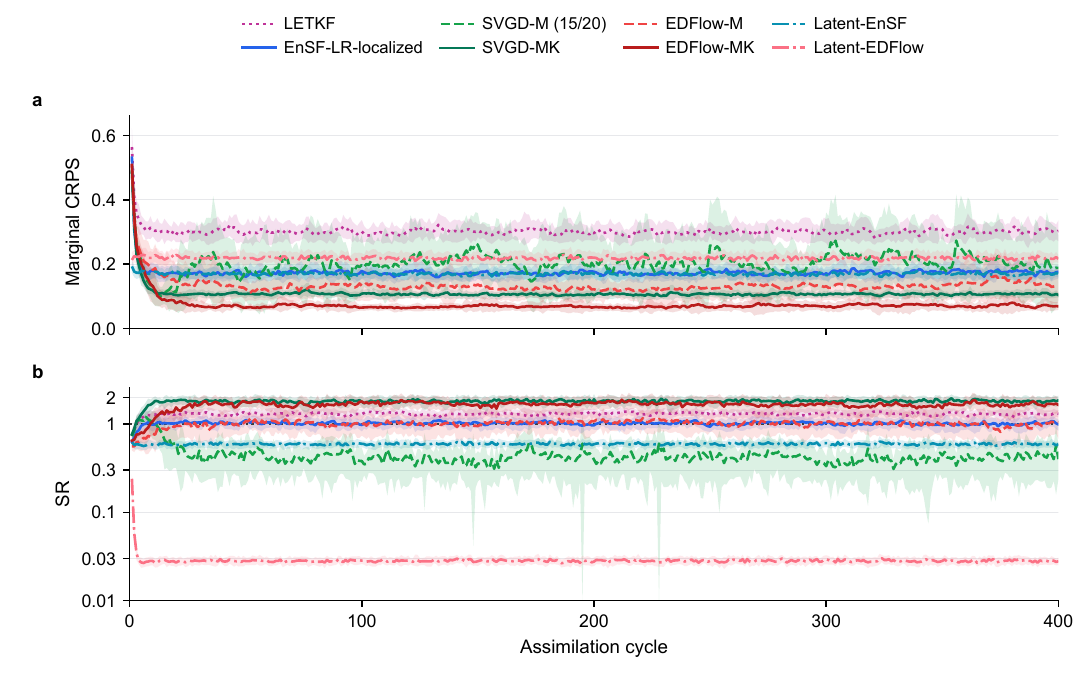}
\caption{KSE coordinate-averaged CRPS (a) and cyclewise SR (b).
Lines show means across completed trajectories, and shaded bands indicate $\pm 1$ sample standard deviation about the mean.}
\label{fig:kse-spread-sr}
\end{figure}

\Cref{tab:kse-frozen-settings} reports the settings for the six physical-space and two latent-space filters.
\Cref{fig:kse-spread-sr} shows how CRPS and SR vary across assimilation cycles.

\begin{table}
\centering
\small
\setlength{\tabcolsep}{4pt}
\caption{Frozen filter settings for the main KSE evaluation. The LETKF
parameters $r$ and $\ell$ use model-space distances. The localization
half-widths $L_{\rm P}$, $L_{\rm M}$, and $L_{\rm LR}$ are in grid points.}
\label{tab:kse-frozen-settings}
\begin{tabularx}{\linewidth}{@{}lYlc@{}}
\toprule
Method & Parameter values & Update scheme & Steps \\
\midrule
LETKF & $(\lambda,r,\ell)=(1.8,0.5,2)$ & Direct update & -- \\
\addlinespace[2pt]
EnSF-LR-localized & $(\epsilon_a,\epsilon_b,L_{\rm LR})=(0.9,0.225,4)$
    & Euler--Maruyama & 300 \\
\addlinespace[2pt]
SVGD-M & $(\eta,L_{\rm P},L_{\rm M})=(0.003,128,32)$ & Euler & 50 \\
\addlinespace[2pt]
SVGD-MK & $(\eta,L_{\rm P},L_{\rm M})=(0.0015,8,64)$, $a=0.2$ & Euler & 50 \\
\addlinespace[2pt]
EDFlow-M & $(\gamma,L_{\rm M})=(10,16)$ & Euler ($\Delta\tau=0.006$) & 50 \\
\addlinespace[2pt]
EDFlow-MK & $(\gamma,L_{\rm M})=(2,64)$, $a=0.2$ & Euler ($\Delta\tau=0.003$) & 50 \\
\addlinespace[2pt]
Latent EnSF & $(\epsilon_a,\epsilon_b)=(0.9,0.5)$ & Euler--Maruyama & 100 \\
\addlinespace[2pt]
Latent EDFlow & $\gamma=2$ & Euler ($\Delta\tau=0.006$) & 50 \\
\bottomrule
\end{tabularx}
\end{table}

\paragraph{Forecast KDE diagnostic.}
Both SVGD variants use the forecast KDE in \cref{eq:l96-svgd-kde}.
We tune the prior bandwidth multiplier $c$ jointly with the step size $\eta$ and transport half-width $L_{\rm M}$, using the same candidate values for $\eta$ and $L_{\rm M}$ as in the corresponding Gaussian-prior searches.
Both variants retain 50 Euler steps.
We select the KDE settings on the same development runs as in the main KSE comparison and evaluate them on the same 20 trajectories.
\Cref{tab:kse-svgd-kde} reports the mean and sample SD across seeds of trajectory averages over cycles 301--400. 

\begin{table}
\centering\small\setlength{\tabcolsep}{3pt}
\caption{KSE forecast KDE diagnostic. Formal scores are means $\pm$
sample SD across completed trajectories.}
\label{tab:kse-svgd-kde}
\begin{tabular}{@{}lcccccc@{}}
\toprule
 & & & & \multicolumn{3}{c}{Formal evaluation} \\
\cmidrule(lr){5-7}
Method & $c$ & $\eta$ & $L_{\rm M}$ & Completed & RMSE & CRPS \\
\midrule
SVGD-M  & 4.0 & 0.003  & 48  & 17/20 & $0.4108\pm0.0647$ & $0.1444\pm0.0294$ \\
SVGD-MK & 1.0 & 0.0015 & 128 & 20/20 & $0.2076\pm0.0108$ & $0.1037\pm0.0039$ \\
\bottomrule
\end{tabular}
\end{table}

\clearpage
\bibliographystyle{cas-model2-names}
\bibliography{references}

\end{document}